\documentclass{article} 
\usepackage{iclr2027_conference,times}
\iclrfinalcopy

\usepackage{amsmath,amsfonts,bm}

\def\eqref#1{equation~\ref{#1}}

\def\1{\bm{1}}

\DeclareMathAlphabet{\mathsfit}{\encodingdefault}{\sfdefault}{m}{sl}
\SetMathAlphabet{\mathsfit}{bold}{\encodingdefault}{\sfdefault}{bx}{n}

\usepackage{hyperref}
\usepackage{url}

\usepackage{latexsym}
\usepackage{lipsum}
\usepackage{booktabs}
\usepackage{graphicx}
\usepackage{subcaption}
\usepackage[table]{xcolor}
\usepackage[T1]{fontenc}
\usepackage[utf8]{inputenc}
\usepackage{microtype}
\usepackage{inconsolata}

\newcommand{\ours}{\textsc{Instill}}

\title{Do LLMs Transfer Structural Knowledge?\\Probing Structural Inference as a Cognitive Capability in LLMs}

\author{Minsung Hwang$^{1}$ \quad Heehyeon Kim$^{1}$ \quad Kyeongryul Lee$^{1}$ \quad Joyce Jiyoung Whang$^{2}$\thanks{Corresponding author.} \\
  $^{1}$School of Computing, KAIST \\
  $^{2}$Department of AI Computing, KAIST \\
  Daejeon, South Korea \\
  \texttt{\{hminsung,heehyeon,klee0257,jjwhang\}@kaist.ac.kr}
}

\begin{document}

\maketitle
\lhead{Preprint}

\begin{abstract}
Structural knowledge refers to relational patterns that capture an underlying organization beyond the specific entities and contexts in which those relations occur. While recent studies have examined cognitive biases and reasoning behaviors in large language models (LLMs), whether LLMs can infer such structures from natural language and transfer them across contexts remains unclear. We introduce \ours, a framework for \underline{IN}vestigating the \underline{ST}ructural \underline{I}nference in \underline{LL}Ms through tasks that require transferring structural knowledge. Each task presents a reference context and four candidate contexts, only one of which preserves the underlying relational structure of the reference. Drawing on five representative structure families motivated by cognitive science, \ours\ constructs diverse structural patterns and contextualizes them as cognitive scenarios grounded in nine domains spanning spatial, social, comparative, and temporal relations. These tasks require models to infer the latent structure from natural language and generalize it across contexts with different entities, relationships, or domains. \ours\ enables controlled analysis of how structural inference varies across structure families, domain congruency, and increasing structure sizes. Our results show that several recent models maintain stable structural inference across domain shifts and increasing structure sizes, whereas smaller variants of the same model families exhibit larger performance drops and greater sensitivity to domain congruency and local relational patterns. 

\end{abstract}

\section{Introduction}
Large language models (LLMs) have shown proficiency in tasks such as logical reasoning, strategic planning, and multi-step inference~\citep{bench3, bench4, bench5, bench6}. These advances have shifted their role from mere task assistants to systems that increasingly resemble partners in thought, capable of reasoning, planning and problem-solving~\citep{intro10, intro0, intro11}. This progression raises the question of whether their apparent proficiency reflects a genuine understanding of the world that supports the abstraction and transfer of knowledge across contexts.

\begin{figure*}[htb!]
\centering
\includegraphics[width=\columnwidth]{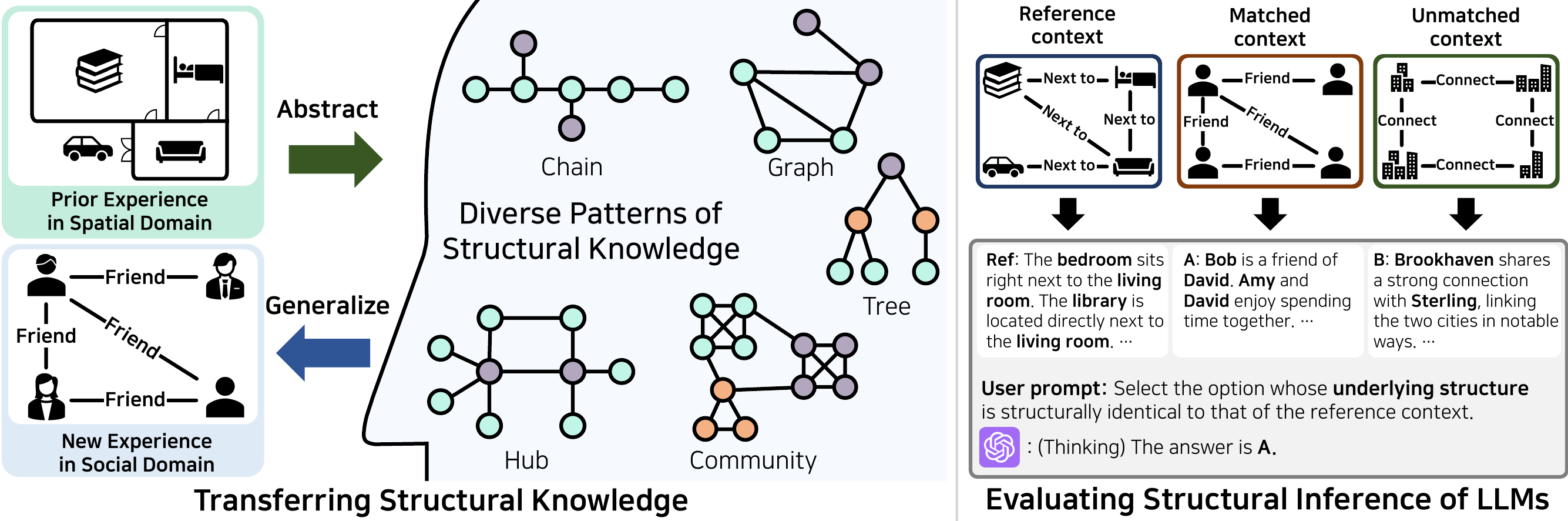}
\caption{The left illustrates the process of human cognition grounded in structural knowledge, where patterns abstracted from prior experience are generalized to new situations. The right depicts \ours, which generates tasks that test whether LLMs can identify the context whose underlying structure matches that of a reference context.}
\label{fig:sk}
\end{figure*}

Decades of research in cognitive science suggest that latent structural representations support generalization across diverse tasks and domains~\citep{intro1, intro2, intro4, intro5}. These representations, referred to as structural knowledge, encode relational patterns abstracted from prior experience and enable generalization to new environments~\citep{rel_3, rel_5}. For instance, in spatial navigation, humans encode environments into relational layouts that reflect the abstract structure of spatial relations, allowing shortcut discovery not directly experienced~\citep{rel_1, intro8, rel_2, rel_8}. Importantly, recent findings suggest that such mechanisms extend beyond physical space, giving rise to form structural knowledge encoding both spatial and non-spatial relations across diverse domains. As shown in Figure~\ref{fig:sk} (left), grounding inference in abstract structures enables generalization across contexts that differ in appearance yet share an underlying structure.

A growing body of work has explored cognitive phenomena in LLMs, such as relational reasoning and cognitive biases~\citep{intro6, rel_13, cogeval, recoglab}. While their findings provide valuable insights into the cognitive behaviors of LLMs, their investigation has largely been confined to specific tasks under controlled settings designed to elicit cognitive effects, leaving the structural transfer of knowledge in LLMs insufficiently explored. 

In this work, we introduce \ours, a framework for \underline{IN}vestigating the \underline{ST}ructural \underline{I}nference in \underline{LL}Ms through tasks that require extracting latent relational structures from cognitive scenarios and transferring this structural knowledge to novel environments. \ours\ is designed to examine how structural inference in LLMs varies across different relational structures and domains. It is not intended to compare LLMs with humans or to assess whether their reasoning aligns with human cognition. As presented in Figure~\ref{fig:sk}, \ours\ draws on representative abstract structures from cognitive science. \ours\ contextualizes these structures into cognitive scenarios grounded in diverse domains, encompassing spatial, social, and temporal situations. It then constructs tasks that require LLMs to generalize and transfer the underlying abstract structures to varied contexts. We summarize our main contributions as follows:

$\bullet$ \textbf{Probing Structural Inference in LLMs.} We present a framework to investigate LLMs' ability to abstract and transfer structural knowledge by identifying shared relational patterns across contexts.\\[3pt]
$\bullet$ \textbf{Cognitive Science-Inspired Task Generation.} \ours\ instantiates cognitive scenarios across diverse domains while preserving their underlying representative relational structures. \\[3pt]
$\bullet$ \textbf{Empirical Analysis of Structural Inference.} Our results reveal distinct patterns of structural inference across LLMs under domain shifts, intervening contexts, and increasing structure sizes.

\section{Background and Related Works}
\paragraph{Structural Knowledge.}
Structural knowledge, also referred to as a cognitive map, serves as an internal model that encodes sensory observations into a structured representation~\citep{rel_3, rel_5}. \citeauthor{rel_2} have shown that the hippocampal–entorhinal system organizes experiences according to relational structures. Although cognitive maps have been investigated in spatial navigation, subsequent studies have demonstrated that the same principles can be extended to non-spatial domains, capturing abstract relations among entities such as those in conceptual spaces~\citep{rel_6, rel_8}. Moreover,~\citeauthor{rel_3} have found that once humans acquire a relational schema, they can transfer it to new contexts.

\begin{figure*}[htb!]
\centering
\includegraphics[width=\columnwidth]{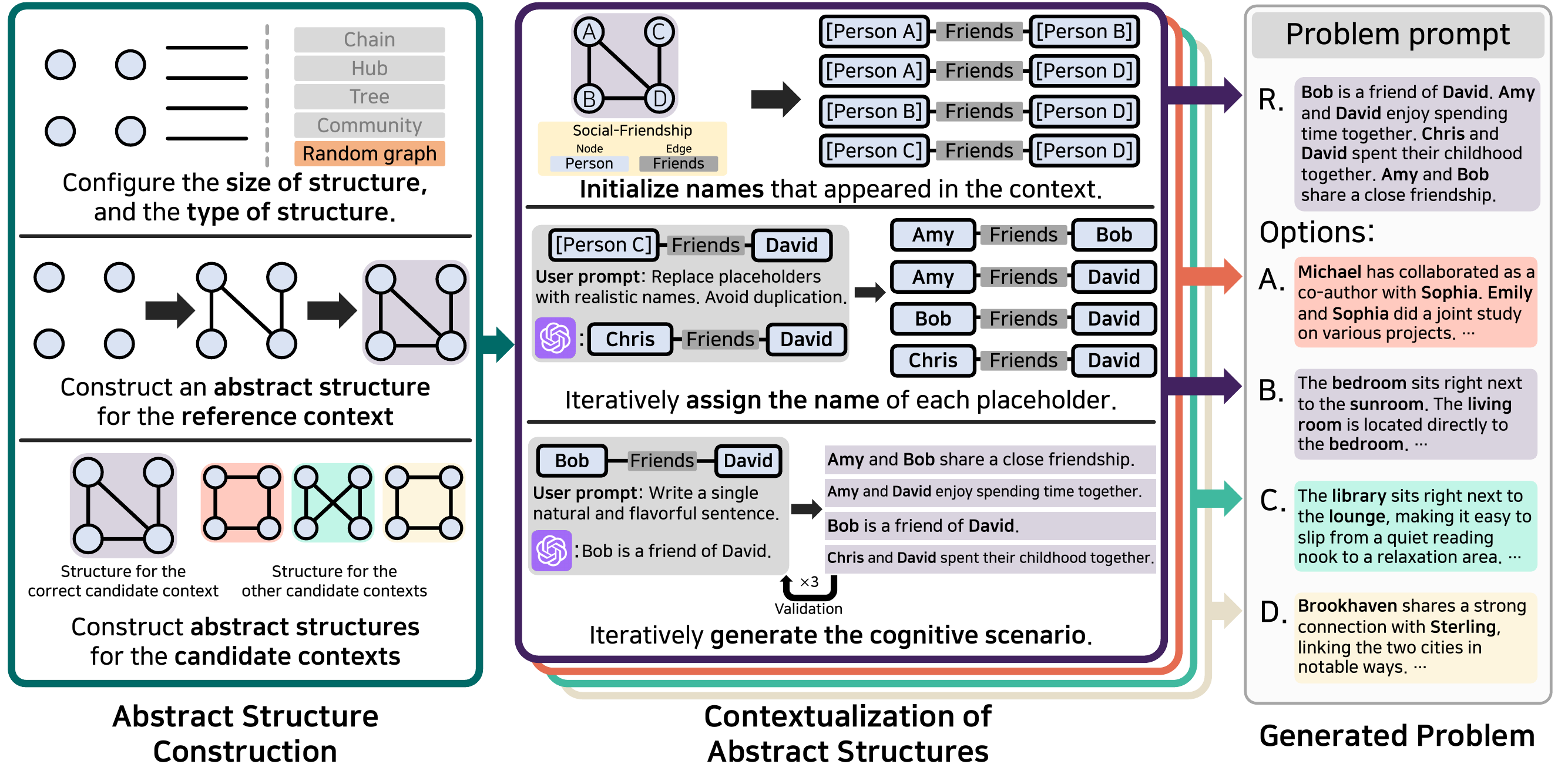}
\caption{Overview of task generation in \ours. After configuring the size and type of the structure, \ours\ constructs abstract structures for the reference and candidate contexts. The abstract structures are then contextualized by iteratively generating cognitive scenarios using GPT-4.1.}
\label{fig:overview}
\end{figure*}

\paragraph{Cognitive Science-inspired Evaluation of LLMs.}
Recent studies inspired by cognitive science explore the cognitive capacities of LLMs~\citep{rel_11, rel_10, rel_12}. CogEval~\citep{cogeval} evaluates goal-directed planning over cognitive maps, asking whether LLMs can use relational representations of an environment to construct and revise plans. ReCogLab~\citep{recoglab} generates configurable tasks to evaluate how LLMs combine relational information within a given context to draw conclusions. {Specifically, it evaluates relational reasoning abilities such as transitive inference and graph traversal, while examining cognitive effects related to premise ordering, congruency, and indeterminacy. In contrast, \ours\ investigates whether LLMs can infer the relational structure implicit in a natural-language description and recognize the same structure in another context, even when the entities, relationship types, and domains differ.}

{These distinct objectives are reflected in how the two frameworks construct the tasks. ReCogLab uses linear chains and randomly generated trees to generate premises from which a model draws a conclusion. In \ours, the structure itself is what the model is asked to match across scenarios. We independently construct five structure families motivated by cognitive science, using generation procedures tailored to the structural characteristics of each family.}

{ReCogLab and \ours\ also vary different factors to answer their respective research questions. ReCogLab varies task difficulty, context length, and premise presentation to examine how these factors affect relational reasoning. \ours\ uses a matching format across five structure families and nine fine-grained domains. We vary the family and size of the underlying structure to examine which relational patterns are harder to transfer. We also vary domain congruency to test whether models can transfer the underlying structure when a distractor shares the reference domain.}

\section{Method: \ours}\label{sec:method}
Since structural knowledge lacks a canonical form of representation, it is challenging to directly infer from a model's responses. This absence of a settled form gives rise to a further elusiveness, as model responses may reflect either genuine structural understanding or mere recall of patterns encountered during training. We propose a framework, \ours, that generates tasks that require LLMs to transfer latent structures embedded in natural-language descriptions, incorporating representative structures widely studied in cognitive science.

\subsection{Overall Framework}

We construct tasks that pair a reference context with four candidate contexts to evaluate whether LLMs can identify and transfer an underlying structure within cognitive scenarios. For each task, we first specify the structural family and size, and then construct the reference and candidate structures accordingly. Exactly one candidate matches the underlying structure of the reference, while the other three serve as structurally different distractors. The candidate structures are programmatically verified to ensure that only the designated candidate is structurally identical to the reference. The resulting structures are then instantiated as cognitive scenarios in natural language, grounded in domains spanning spatial, social, comparative, and temporal relations. The four options are randomly shuffled to mitigate answer position bias. Figure~\ref{fig:overview} outlines the overall task generation pipeline, which consists of abstract structure construction (\S~\ref{sec:asc}) followed by the contextualization of those structures as natural language scenarios (\S~\ref{sec:cas}).

\subsection{Abstract Structure Construction}\label{sec:asc}
\begin{figure}[t!]
\centering
\includegraphics[width=\linewidth]{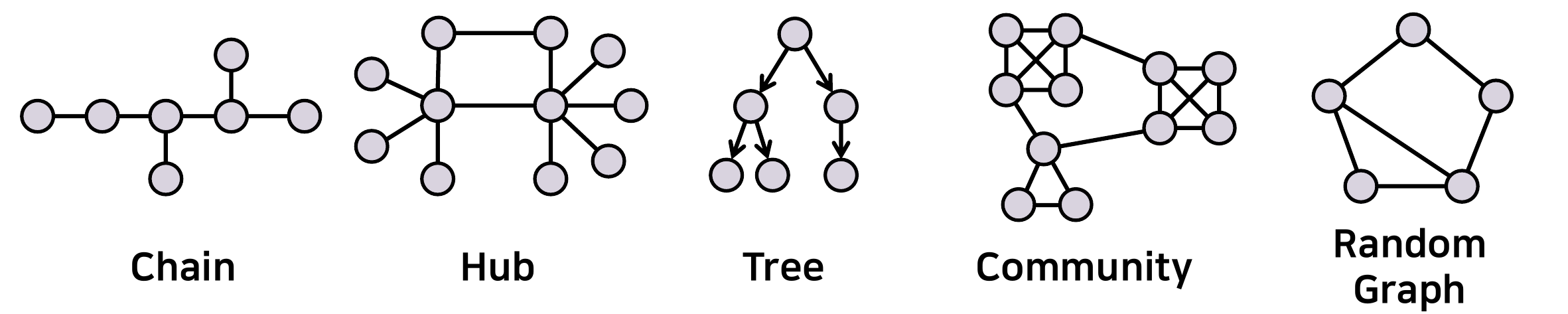}
\caption{Representative examples of the five structural families used in \ours.}
\label{fig:structure}
\end{figure}

We first construct the underlying relational structure of each context, which is represented as a graph whose nodes represent the entities within the context and edges, either directed or undirected, represent the relations among them. Figure~\ref{fig:structure} shows examples of each structure. Our analysis focuses on five families of representative graph structures, \textit{chain}, \textit{hub}, \textit{tree}, \textit{community}, and \textit{random graph}, which serve as abstract patterns for structural inference. {For each task, the reference and all candidate contexts share the same number of nodes. They also share the same number of edges, except for community structures, where the number of edges depends on the number and sizes of communities.} 

\paragraph{Chain.}
Human cognition exhibits a propensity to organize information in sequential patterns, as demonstrated in studies of spatial navigation where path integration relies on successive steps and hippocampal place and grid cells encode ordered trajectories.~\citep{rel_4, rel_3, rel_7}. Such sequential structures are central to cognitive processes, including chunking and sequential planning that decompose complex tasks into smaller components and organize them~\citep{rel_16}. To capture this property, we construct a family of chain structures, encompassing both undirected and directed types. Each structure consists of a primary chain of nodes with branches of varying lengths attached at randomly selected positions, such as a main road with side streets, or a storyline with subplots.

\paragraph{Hub.}
Centralization is a prominent property of human cognition, which serves as a key determinant of how humans organize relations and information~\citep{rel_6}. This property manifests in the influence of key individuals within social networks and in the organization of core concepts in semantic memory, which anchor clusters of related knowledge~\citep{rel_6}. Furthermore, neuroscientific evidence shows that certain regions of the brain function as hubs, integrating distributed sensory and mnemonic information~\citep{hub_2, hub_3, hub_4, hub_5}. These findings suggest that hub structures support the organization and retrieval of relational information. We construct a family of hub structures in which a small number of nodes connect to the majority of others. Specifically, up to three nodes are randomly selected and interconnected, after which all remaining nodes are attached to one of them. The remaining edge budget is allocated to connections among non-hub nodes.

\paragraph{Tree.}
A tree is a hierarchical structure rooted at a single node, in which each non-root node has exactly one parent and any two nodes are connected by a unique path. Such hierarchical relations are exemplified in linguistic parse trees, family trees, and taxonomies, which provide schematic forms that organize knowledge~\citep{rel_6, rel_3}. By structuring information into ordered layers, tree structures facilitate the integration of new concepts into existing knowledge and support inference across varying levels of abstraction~\citep{rel_15, rel_16, rel_4, rel_8}. Thus, the tree serves as a cognitive schema for abstracting hierarchical relations from new environments. We construct a family of tree structures by designating a root node and iteratively attaching child nodes. 

\paragraph{Community.}
A community structure comprises densely connected subgraphs with sparse inter-group connections, a pattern frequently observed in social and biological systems~\citep{rel_1, rel_3}. Research in cognitive science suggests that humans represent and remember networks by abstracting groups as cognitive units, rather than focusing on individual nodes~\citep{community_1, community_2, rel_3, community_3}. This abstraction reduces complexity and supports efficient reasoning over group-level structure. To construct a family of community structures, we specify the number of communities and randomly assign nodes to them. Within each community, all pairs of nodes are connected to form a clique. Subsequently, a small number of edges are placed between communities to ensure connectivity. 

\paragraph{Random graph.}
We generate random graphs to model more general topologies that the aforementioned structures cannot capture. To ensure connectivity, we construct a random spanning tree for the specified number of nodes, then add the remaining edges. Directions of edges are assigned based on a random topological ordering of the nodes, ensuring acyclicity consistent with real-world settings.

\begin{figure*}[t!]
\centering
\includegraphics[width=\columnwidth]{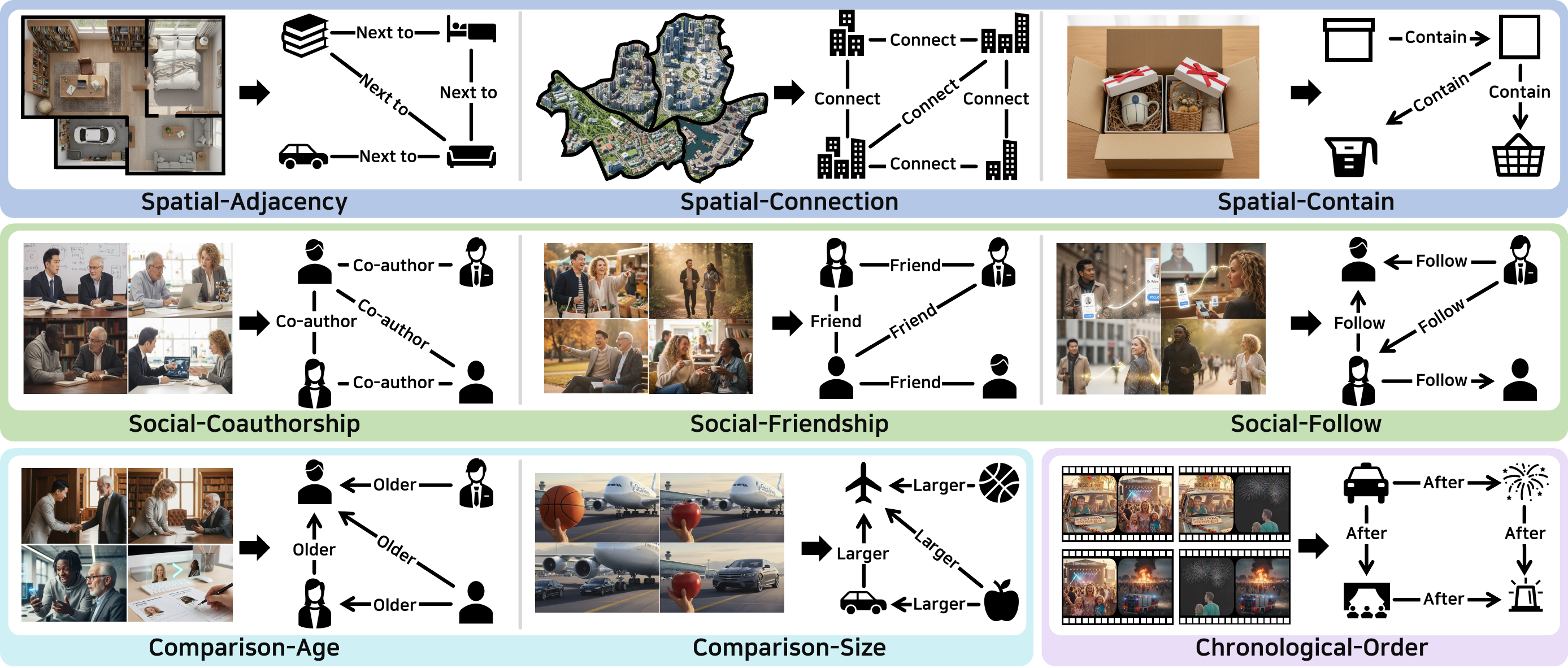}
\caption{Example scenarios across diverse domains and their underlying structures\protect\footnotemark. The first row illustrates spatial situations. The second row depicts various social relationships. The third row presents situations involving comparative relationships and partial temporal ordering among events.}
\label{fig:domain}
\end{figure*}

\footnotetext{Images are generated by Gemini-2.5-Flash.}

\subsection{Contextualization of Abstract Structures}\label{sec:cas}
We ground abstract structures in diverse domains, contextualizing them into cognitive scenarios described in natural language. By obscuring the abstract structure with surface-level details, our approach allows us to probe whether models can transfer structural knowledge across varied contexts.

\subsubsection{Grounding Structures in Domains}
We introduce nine fine-grained domains for grounding abstract structures, spanning spatial, social, and temporal situations in which relational structure is essential. Each domain is named in the format “\textit{relation category} – \textit{relation type}”, where the relations indicate the relationships that constitute the domain. Figure~\ref{fig:domain} illustrates the representative scenarios that include relations in each domain.

\paragraph{Spatial relationships.} Domains with spatial relationships encode physical layouts and spatial relations inferred from observations~\citep{spatial}. \textit{Spatial-adjacency} describes adjacency relations among rooms, capturing local relational layouts by specifying which spaces are connected. \textit{Spatial-connection} captures inter-city connectivity that represents road connections among cities, conveying how humans organize large-scale environments into network-like maps that support the planning of routes. \textit{Spatial-contain} represents hierarchical containment, where the relations specify the asymmetric inclusion relations of boxes, designed to capture how humans track nested spatial relations and reason about inclusion and enclosure.

\paragraph{Non-spatial Relationships}
Empirical research in cognitive science has examined structural schemas across non-spatial domains, including social relations, comparative judgments, and temporal reasoning~\citep{rel_6, rel_5, rel_8}. \textit{Social-friendship} captures friendship relations among individuals, representing their social connections. \textit{Social-coauthorship} captures relationships among researchers. \textit{Social-follow} captures asymmetric follower–followee relations on social networks. These domains infuse the structures with a distinct social character, as friendships, collaborations, and asymmetries of influence manifest as patterns of connection. We further incorporate comparative and temporal relationships, capturing asymmetric relational dynamics. \textit{Comparison-age} models relative age comparison between individuals, and \textit{Comparison-size} represents comparative relations of physical size among real-world objects. \textit{Chronological-order} represents partially observed precedence relationships among events, capturing their temporal relationships.

\subsubsection{Generating Cognitive Scenarios}
To derive domain-specific context from abstract structures, we initialize nodes and edges as placeholders tailored to the target domain. We then traverse the structure with GPT-4.1, instantiating each edge and its associated nodes as a relation and entities. In this way, abstract structures are contextualized into coherent descriptions, augmented with diverse flavor text. However, as LLM-generated descriptions may not fully preserve the intended semantics, we employ iterative self-validation, in which the model assesses the semantic fidelity of each generated sentence. This procedure iterates up to three times, with persistent failures replaced by predefined domain-specific expressions of relations. Prompts for cognitive scenario generation and self-validation are provided in Appendix~\ref{sec:app_prompt}, while templates and examples of the generated tasks are presented in Appendix~\ref{sec:app_example}.

\begin{table*}[t]
\caption{Performance of structural inference across structure families, measured by exact-match accuracy. \textit{Rand.} and \textit{All} indicate random graphs and the average over structures. We report the mean and standard deviation over three runs.}
\small
\centering
\renewcommand{\arraystretch}{1} 
\setlength{\tabcolsep}{0.4em} 
\begin{tabular}{l c c c c c c}
\toprule
 & \multicolumn{1}{c}{\textit{Chain}}
 & \multicolumn{1}{c}{\textit{Hub}}
 & \multicolumn{1}{c}{\textit{Tree}} 
 & \multicolumn{1}{c}{\textit{Community}}
 & \multicolumn{1}{c}{\textit{Rand.}}
 & \multicolumn{1}{c}{\textit{All}} \\
\hline
\addlinespace[1pt]
GPT-4.1 & 0.51 $\pm$ 0.01 & 0.70 $\pm$ 0.04 & 0.42 $\pm$ 0.04 & 0.54 $\pm$ 0.03 & 0.68 $\pm$ 0.00 & 0.57 $\pm$ 0.01  \\
GPT-4.1-mini & 0.33 $\pm$ 0.01 & 0.41 $\pm$ 0.04 & 0.32 $\pm$ 0.03 & 0.27 $\pm$ 0.02 & 0.54 $\pm$ 0.02 & 0.37 $\pm$ 0.01  \\
GPT-4.1-nano & 0.20 $\pm$ 0.02 & 0.27 $\pm$ 0.04 & 0.24 $\pm$ 0.03 & 0.24 $\pm$ 0.05 & 0.30 $\pm$ 0.01 & 0.25 $\pm$ 0.00  \\
\addlinespace[1pt]
\hline
\addlinespace[1pt]
GPT-5 & \underline{0.97 $\pm$ 0.00} & \textbf{1.00 $\pm$ 0.00} & 0.90 $\pm$ 0.01 & \underline{0.98 $\pm$ 0.00} & 0.96 $\pm$ 0.00 & 0.96 $\pm$ 0.00  \\
GPT-5-mini & 0.90 $\pm$ 0.03 & \underline{0.99 $\pm$ 0.01} & 0.90 $\pm$ 0.00 & 0.92 $\pm$ 0.02 & 0.96 $\pm$ 0.00 & 0.93 $\pm$ 0.00  \\
GPT-5-nano & 0.72 $\pm$ 0.02 & 0.80 $\pm$ 0.00 & 0.68 $\pm$ 0.03 & 0.41 $\pm$ 0.03 & 0.78 $\pm$ 0.00 & 0.68 $\pm$ 0.01 \\
\addlinespace[1pt]
\hline
\addlinespace[1pt]
GPT-5.4 & \textbf{0.99 $\pm$ 0.01} & \textbf{1.00 $\pm$ 0.00} & \textbf{0.97 $\pm$ 0.01} & \textbf{0.99 $\pm$ 0.00} & \textbf{0.99 $\pm$ 0.00} & \textbf{0.99 $\pm$ 0.00} \\
GPT-5.4-mini & 0.94 $\pm$ 0.01 & \underline{0.99 $\pm$ 0.01} & \underline{0.93 $\pm$ 0.01} & 0.96 $\pm$ 0.02 & 0.96 $\pm$ 0.01 & 0.96 $\pm$ 0.00 \\
GPT-5.4-nano & 0.92 $\pm$ 0.01 & \textbf{1.00 $\pm$ 0.00} & \underline{0.93 $\pm$ 0.01} & \textbf{0.99 $\pm$ 0.02} & 0.95 $\pm$ 0.01 & 0.96 $\pm$ 0.01  \\
\addlinespace[1pt]
\hline
\addlinespace[1pt]
Gemini-2.5-Flash & 0.87 $\pm$ 0.00 & 0.97 $\pm$ 0.00 & 0.82 $\pm$ 0.00 & 0.95 $\pm$ 0.00 & 0.95 $\pm$ 0.00 & 0.91 $\pm$ 0.00  \\
{Gemini-2.5-Flash-lite} & 0.51 $\pm$ 0.00 & 0.75 $\pm$ 0.00 & 0.34 $\pm$ 0.00 & 0.59 $\pm$ 0.01 & 0.63 $\pm$ 0.00 & 0.57 $\pm$ 0.00  \\
\addlinespace[1pt]
\hline
\addlinespace[1pt]
Grok-4 & \underline{0.97 $\pm$ 0.00} & \textbf{1.00 $\pm$ 0.00} & \textbf{0.97 $\pm$ 0.01} & \underline{0.98 $\pm$ 0.00} & \underline{0.98 $\pm$ 0.00} & \underline{0.98 $\pm$ 0.00} \\
Grok-3-mini & 0.58 $\pm$ 0.04 & 0.82 $\pm$ 0.02 & 0.55 $\pm$ 0.06 & 0.35 $\pm$ 0.04 & 0.77 $\pm$ 0.00 & 0.62 $\pm$ 0.02  \\
\addlinespace[1pt]
\hline
\addlinespace[1pt]
\rowcolor{gray!15}
\textit{- Average per structure} & 0.73 & 0.83 & 0.69 & 0.71 & 0.81 & 0.75 \\
\hline 
\end{tabular}
\label{tab:main}
\end{table*}

\section{Experiments}\label{sec:exp}
\subsection{Experimental Settings}\label{sec:settings}
We investigate structural inference in LLMs across different structure families, domain congruency, and structure sizes with \ours. Our experiments encompass a series of GPT-4.1~\citep{gpt41}, GPT-5~\citep{gpt5}, and GPT-5.4~\citep{gpt54} from OpenAI, Gemini-2.5-Flash-Lite and Gemini-2.5-Flash~\citep{gemini} from Google, and Grok-3-mini and Grok-4~\citep{grok} from xAI. All of these models are representative of recent LLMs with reasoning capability. Further details, including inference settings, repeated runs, and answer parsing, are provided in Appendix~\ref{sec:app_exp}. 







\begin{table*}[t]
\caption{Performance of structural inference across families of abstract structures under congruent ($\equiv$) and incongruent ($\not\equiv$) settings. \textit{Rand.} and \textit{All} indicate random graphs and the average over structures.}
\small
\centering
\renewcommand{\arraystretch}{1} 
\setlength{\tabcolsep}{0.7em}  
\begin{tabular}{lc@{\hspace{0.2em}}c c@{\hspace{0.2em}}c c@{\hspace{0.2em}}c c@{\hspace{0.2em}}c c@{\hspace{0.2em}}c c@{\hspace{0.2em}}c}
\toprule
 & \multicolumn{2}{c}{\textit{Chain}}
 & \multicolumn{2}{c}{\textit{Hub}}
 & \multicolumn{2}{c}{\textit{Tree}} 
 & \multicolumn{2}{c}{\textit{Community}}
 & \multicolumn{2}{c}{\textit{Rand.}}
 & \multicolumn{2}{c}{\textit{All}} \\
 & $\equiv$ & $\not\equiv$ & $\equiv$ & $\not\equiv$ & $\equiv$ & $\not\equiv$ & $\equiv$ & $\not\equiv$ & $\equiv$ & $\not\equiv$ & $\equiv$ & $\not\equiv$ \\
\addlinespace[0.7pt]
\hline
\addlinespace[0.7pt]
GPT-4.1        & 0.89 / & 0.32  & 0.82 / & 0.55  & 0.92 / & 0.11 & 0.86 / & 0.24 & 0.86 / & 0.41 & 0.87 / & 0.33 \\
GPT-4.1-mini   & 0.84 / & 0.18 & 0.86 / & 0.14 & 0.93 / & 0.03 & 0.89 / & 0.02 & 0.86 / & 0.27 & 0.87 / & 0.13 \\
GPT-4.1-nano   & 0.92 / & 0.02 & 0.88 / & 0.02 & 0.95 / & 0.03 & 0.89 / & 0.01 & 0.91 / & 0.04 & 0.91 / & 0.02 \\
\addlinespace[0.7pt]
\hline
\addlinespace[0.7pt]
GPT-5        & 0.98 / & 0.81 & 1.00 / & 1.00 & 0.98 / & 0.92 & 1.00 / & 0.97 & 0.98 / & 0.91 & 0.99 / & 0.92 \\
GPT-5-mini   & 0.95 / & 0.74 & 1.00 / & 0.99 & 0.97 / & 0.74 & 0.98 / & 0.81 & 0.98 / & 0.83 & 0.98 / & 0.82 \\
GPT-5-nano   & 0.90 / & 0.49 & 0.85 / & 0.68 & 0.88 / & 0.39 & 0.77 / & 0.20 & 0.90 / & 0.56 & 0.86 / & 0.46 \\
\addlinespace[0.7pt]
\hline
\addlinespace[0.7pt]
GPT-5.4 & 0.98 / & 0.96 & 1.00 / & 1.00 & 0.99 / & 1.00 & 1.00 / & 1.00 & 1.00 / & 0.99 & 0.99 / & 0.99 \\
GPT-5.4-mini & 0.97 / & 0.86 & 1.00 / & 1.00 & 0.94 / & 0.89 & 0.98 / & 0.97 & 0.96 / & 0.90 & 0.97 / & 0.91 \\
GPT-5.4-nano & 0.98 / & 0.79 & 0.99 / & 0.98 & 0.98 / & 0.83 & 0.99 / & 0.89 & 0.97 / & 0.83 & 0.98 / & 0.85 \\
\hline
\addlinespace[0.7pt]
Gemini-2.5-Flash      & 0.98 / & 0.70 & 0.97 / & 0.97 & 0.90 / & 0.62 & 0.97 / & 0.94 & 0.96 / & 0.79 & 0.96 / & 0.80 \\
Gemini-2.5-Flash-lite & 0.94 / & 0.16 & 0.94 / & 0.35 & 0.92 / & 0.08 & 0.75 / & 0.25 & 0.89 / & 0.31 & 0.89 / & 0.23 \\
\addlinespace[0.7pt]
\hline
\addlinespace[0.7pt]
Grok-4    & 0.99 / & 0.91 & 1.00 / & 1.00 & 0.99 / & 0.98 & 0.99 / & 0.98 & 0.99 / & 0.99 & 0.99 / & 0.97 \\
Grok-3-mini  & 0.93 / & 0.42 & 0.90 / & 0.58 & 0.91 / & 0.15 & 0.95 / & 0.02 & 0.93 / & 0.51 & 0.92 / & 0.34 \\
\addlinespace[-2pt]
\bottomrule
\end{tabular}
\label{tab:domain}
\end{table*}

\subsection{Evaluation across Structure Families}\label{sec:exp_structure}
We first investigate whether LLMs can generalize structural knowledge across diverse families of abstract structures, where both the reference and candidate contexts are drawn from the same domain. As presented in Table~\ref{tab:main}, the most consistent success arises on hub structures and random graphs, indicating that LLMs are often able to abstract underlying structure when supported by either strong centralization, as in hubs, or by the absence of distinct patterns, as in random graphs, alleviating the burden of local relational constraints. In contrast, most LLMs struggle with transferring tree structures, which require integrating relations across multiple hierarchical levels. They also encounter difficulty with community structures, which demand compressing densely interconnected communities into higher-order units while tracking sparse inter-community relations. In addition, transferring chain structures poses challenges in organizing sequential relations across ordered sequences. These results underscore the varying difficulty of abstracting underlying structures. 

The results also reveal a substantial performance gap across models. Models such as GPT-4.1-nano, GPT-5-nano, and Grok-3-mini degrade sharply, as they struggle to abstract the underlying structure across most structural families. In contrast, flagship models, including GPT-5.4 and Grok-4, remain consistently strong across structure families. The pattern is not explained by scale alone, as GPT-5.4-mini/nano also perform robustly. This suggests that recent model families exhibit substantial progress in structural inference, while the performance gaps among their smaller variants indicate that this ability remains closely tied to model capacity.

We analyze whether the observed performance gaps are related to simple shortcuts. We consider a count-based heuristic that selects a candidate with the same number of entities as the reference, along with a BERT embedding-based heuristic that selects the candidate with the highest similarity. The count-based heuristic remains near chance, while the embedding-based heuristic performs only slightly above chance. In addition, we also examine whether differences in inference-time reasoning effort help explain the performance gaps across models. The results show that models using more reasoning tokens do not consistently achieve higher accuracy, indicating that the observed performance gap cannot be attributed simply to greater inference-time reasoning effort. Detailed analyses of the heuristic baselines and reasoning effort are provided in Appendix~\ref{sec:heuristic_main} and~\ref{sec:reasoning}.

{We further examine the effects of explicit graph terminology and degree-based cues on structural inference. Replacing the original instruction with one that asks which situation preserves the same relationships as the reference reduces accuracy, but the performance trends across models remain largely unchanged. We also evaluate a more challenging setting in which all candidates share the reference’s degree sequence. The results show that the flagship models, including GPT-5.4 and GPT-5, maintain high accuracy, while their mini variants exhibit larger declines. These observations are consistent with our main findings, as models that achieve higher performance on structural inference tasks tend to show smaller performance declines under more challenging conditions. Detailed results and discussion are provided in Appendix~\ref{sec:prompt-wording} and~\ref{sec:degree-matching}.}
\begin{table*}[t]
\caption{Variance in the performance of structural inference across domains. For each abstract structure, the average (\textit{avg.}) and standard deviation (\textit{std.}) across domains are reported.}
\small
\centering
\renewcommand{\arraystretch}{1}
\begin{tabular*}{\linewidth}{@{\extracolsep{\fill}}lcccccccccc}
\toprule
 & \multicolumn{2}{c}{\textit{Chain}}
 & \multicolumn{2}{c}{\textit{Hub}}
 & \multicolumn{2}{c}{\textit{Tree}} 
 & \multicolumn{2}{c}{\textit{Community}}
 & \multicolumn{2}{c}{\textit{Rand.}} \\
 & \textit{avg.} & \textit{std.} & \textit{avg.} & \textit{std.} & \textit{avg.} & \textit{std.} & \textit{avg.} & \textit{std.} & \textit{avg.} & \textit{std.} \\
\hline
\addlinespace[1pt]
GPT-5        & 0.99 & 0.02 & 1.00 & 0.00 & 0.96 & 0.05 & 1.00 & 0.00 & 0.98 & 0.02 \\
GPT-5-nano   & 0.92 & 0.07 & 0.85 & 0.07 & 0.88 & 0.13 & 0.77 & 0.05 & 0.90 & 0.07 \\
\addlinespace[1pt]
\hline
\addlinespace[1.5pt]
GPT-5.4        & 0.98 & 0.00 & 1.00 & 0.00 & 0.99 & 0.00 & 1.00 & 0.00 & 1.00 & 0.01 \\
GPT-5.4-nano   & 0.98 & 0.04 & 0.99 & 0.02 & 0.98 & 0.00 & 0.99 & 0.02 & 0.97 & 0.05 \\
\bottomrule
\end{tabular*}
\label{tab:variance_domain}
\end{table*}
\begin{figure*}[t]
\centering
\includegraphics[width=\columnwidth]{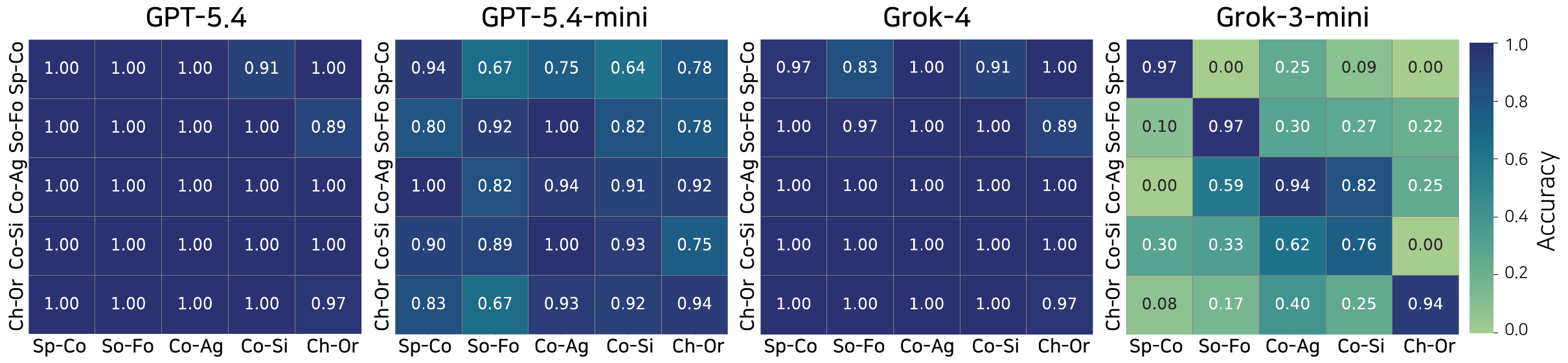}
\caption{Heatmaps of performance on structural inference of LLMs, where columns indicate the domain of the reference context, and rows indicate that of the correct candidate. Domains are abbreviated: \textit{Spatial-Contain} (Sp-Co), \textit{Social-Follow} (So-Fo), \textit{Comparison-Age} (Co-Ag), \textit{Comparison-Size} (Co-Si), \textit{Chronological-Order} (Ch-Or).}
\label{fig:hitmap}
\end{figure*}

\subsection{Evaluation under Domain Congruency}\label{sec:exp_domain}
We further examine structural inference in a setting to disentangle the capability to abstract structure from reliance on surface domain cues. The domains of reference and candidate contexts are sampled independently, with the correct candidate evaluated under two conditions: congruent ($\equiv$), where the domain of the correct candidate matches that of the reference, and incongruent ($\not\equiv$), where they differ. Specifically, in the $\equiv$ condition, the correct option is drawn from the same domain as the reference, while the remaining options are sampled from randomly selected domains. In the $\not\equiv$ condition, the correct option is required to come from a different domain, while the incorrect options are sampled so that at least one shares the reference domain.

As shown in Table~\ref{tab:domain}, flagship models, such as GPT-5.4 and Grok-4, exhibit relatively small performance gaps between congruent and incongruent settings, indicating that their structural transfer performance remains robust across varied domains. In contrast, smaller models, such as GPT-5.4-nano and Grok-3-mini, show a stronger dependence on domain congruency, with marked performance degradation when the reference and candidate contexts belong to different domains. 

To examine this trend at a finer granularity, Figure~\ref{fig:hitmap} presents performance across individual pairs of reference and candidate domains. Smaller models, particularly GPT-5.4-mini and Grok-3-mini, exhibit pronounced disparities between domain pairs: darker diagonal regions indicate stronger performance when the domains are congruent, whereas brighter off-diagonal regions reflect substantial degradation when congruency cues are absent. Their often asymmetric off-diagonal patterns further indicate that transfer performance varies considerably depending on the specific direction of the domain pair. By comparison, flagship models maintain more uniform and symmetric accuracy across diverse domain pairs, suggesting less dependence on domain-specific signals. These patterns indicate that smaller models are more sensitive to domain cues rather than the underlying structure. 

For heuristic baselines, the count-based heuristic also remains near chance in both conditions, whereas the
embedding-based heuristic performs nearly perfectly in the congruent setting but collapses to near-zero accuracy in the incongruent setting. This contrast suggests that semantic similarity provides a strong shortcut in the congruent setting, thereby widening the gap between the two conditions when models rely on domain cues. Detailed results are provided in Appendix~\ref{sec:heuristic_cong}.

In addition, we compare performance for each abstract structure across domains to examine whether the results are affected by structure-domain compatibility, as the same structure can become easier to infer in domains where training data of LLMs provides familiar relational patterns beyond the abstract structure itself. As shown in Table~\ref{tab:variance_domain}, we report the average and standard deviation across domain under the congruent setting. GPT-5.4 and GPT-5 exhibit low variation across domains, whereas GPT-5.4-nano and GPT-5-nano show relatively larger variation. These results suggest that high performance is accompanied by lower sensitivity across domains, indicating stable transfer of the underlying relational structure.

\begin{figure}[t!]
\centering
\includegraphics[width=0.9\linewidth]{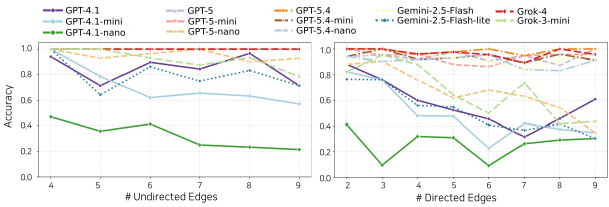}
\caption{Performance on tasks constructed by random graphs with varying numbers of edges.}
\label{fig:scaling}
\end{figure}

\subsection{Scaling Analysis of Structure Sizes}\label{sec:exp_scaling}
We examine how the size of an abstract structure affects structural inference by evaluating model performance on tasks with increasing numbers of edges. As depicted in Figure~\ref{fig:scaling}, GPT-5.4, Gemini-2.5-Flash, and Grok-4 maintain strong performance as the number of edges increases, with only modest degradation on directed structures. This suggests that their structural inference remains stable even under larger abstract structures. However, smaller variants exhibit clearer performance degradation as structure size increases, with steeper declines on directed structures. This suggests that asymmetric relations impose additional constraints on structural inference, since directionality requires models to preserve not only connectivity but also the ordered composition of relations. Meanwhile, as the number of edges of structures increases, they often exhibit occasional spikes in accuracy. Prior work has revealed that LLMs tend to exhibit bias toward locally coherent patterns, such as triangles, in recall on graph structures~\citep{llm_recall}. These local motifs may provide salient cues for smaller models, partially compensating for the increased difficulty of structural inference. Further analyses under recalling context settings and experimental results on open-source LLMs are provided in Appendix~\ref{sec:exp_recall} and~\ref{sec:app_open}, respectively.

\subsection{Human Audit of Generated Contexts}
During contextualization, each generated sentence undergoes an iterative self-validation process. GPT-4.1 evaluates whether the sentence preserves the entities and relation specified by the source edge, including relation direction where applicable. If the sentence fails this evaluation, the validation feedback is used to regenerate it. This process is repeated up to three times, after which a predefined domain expression is used if the generated sentence still fails validation. 

To further verify the fidelity of the generated sentences, we conducted an additional human audit. Four annotators who were not involved in this study independently evaluated 260 sentences uniformly sampled across all applicable combinations of structure families and domains. For each sentence, annotators were provided with the corresponding edges. They judged whether the sentence correctly represented both entities and their relation, including relation direction for directed domains. The generated sentences achieved a mean accuracy of 99.23\%, with individual annotator scores ranging from 98.46\% to 99.62\%. The mean pairwise agreement across the six annotator pairs was 98.85\%, and all four annotators agreed on 255 of the 260 sentences. These results indicate that the contextualization procedure preserves the predefined relational information with high reliability.

\section{Discussion and Conclusion}
\label{sec:conclusion}
We investigate whether LLMs can abstract and transfer structural knowledge across contexts in diverse domains. \ours\ constructs abstract structures from five representative families inspired by cognitive science, grounds them in nine fine-grained domains, and contextualizes them as cognitive scenarios described in natural language. Importantly, our work is not intended as a direct comparison between LLMs and humans. Humans acquire structural knowledge through real-world experience, including spatial navigation, social interaction, and temporal reasoning, whereas LLMs do not have direct access to the perceptual signals and encounter such structure primarily through language. Accordingly, we instantiate abstract relational structures as natural-language scenarios, providing a controlled setting for examining structural transfer in a modality accessible to language models.

Our findings suggest that recent LLMs exhibit a substantial capacity to transfer structural knowledge across contexts, although this capability remains dependent on model family and scale. Smaller models not only achieve lower overall accuracy but also show greater sensitivity to domain congruency and local relational patterns, suggesting reliance on superficial signals rather than the underlying abstract structure. In contrast, stronger models exhibit more consistent performance across these variations, indicating greater robustness in transferring the same underlying structure across contexts.

\section*{AI Use Statement}

In this work, we used generative AI tools to generate synthetic data. As described in Section~\ref{sec:cas} and Appendix~\ref{sec:app_prompt}, GPT-4.1 was used to verbalize predefined edges as natural language scenarios. The underlying graph structures, structural labels, and answer keys were produced programmatically, and the generated sentences underwent iterative validation and human audit.

Additionally, generative AI tools were used to create some of the illustrative images in Figure~\ref{fig:domain} solely to support the explanation and understanding of the corresponding domains. They were also used for proofreading, grammar correction, and minor stylistic edits to improve the readability of the manuscript. They were not used to develop the research ideas, methods, or claims. The authors reviewed all work produced with AI assistance and take responsibility for the final content of this work, including its text, claims, and generated artifacts.

We did not use generative AI tools to develop theoretical models or conceptual frameworks, formulate mathematical claims, provide critical ingredients for proving mathematical claims, assist in writing proofs, propose or refine hypotheses, design or provide feedback on the research methodology or experiments, implement methods, assist with translation, clean or reformat datasets, support qualitative or thematic data analysis, or interpret the experimental results.

\section*{Ethics statement}

This study evaluates language models using synthetic natural language scenarios. It does not use private personal data or involve applications that directly affect individuals. The human audit involved four annotators who assessed whether generated sentences faithfully represented their corresponding edges. This component was reviewed and approved by the Institutional Review Board of the authors' institution. The approval identifier is withheld during anonymous review and will be provided in the final version. We do not identify any additional material ethical concerns arising from the study.

\section*{Reproducibility statement}
The methodology and task construction procedure are described in Section~\ref{sec:method} and Appendix~\ref{sec:app_detail}. The experimental settings and evaluation protocol are provided in Section~\ref{sec:exp} and Appendix~\ref{sec:app_exp}. 



\bibliography{iclr2027_conference}
\bibliographystyle{iclr2027_conference}

\newpage
\appendix

\section{Additional Details for \ours}\label{sec:app_detail}
In this section, we provide the additional details and examples for \ours. 


\subsection{Detailed Procedure and Prompts of Contextualization}\label{sec:app_prompt}

\begin{figure}[!h]
\centering
\includegraphics[width=\columnwidth]{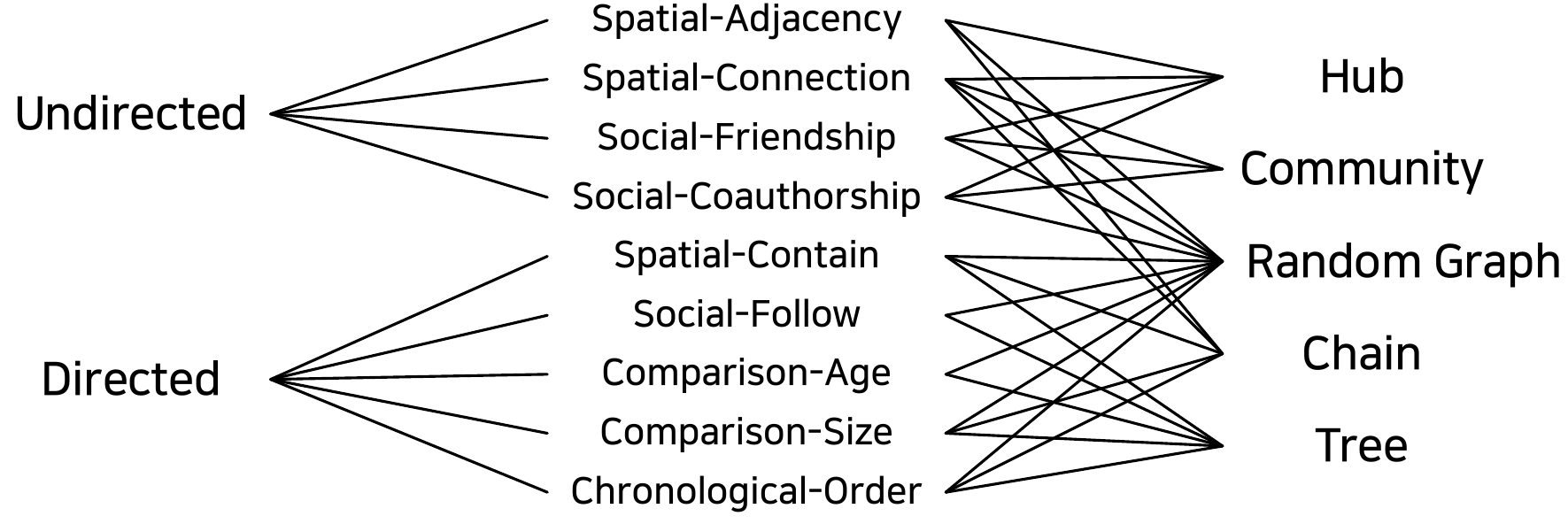}
\caption{Combinations of edge directions, domains, and structures employed for the problem.}
\label{fig:appn1}
\end{figure}

In \ours, the domains used for the contextualization step were chosen to model real-world situations. Consequently, each fine-grained domain imposes inherent constraints on the structural families it can plausibly exhibit. For example, in the chronological-order domain, which represents temporal relations among events, the structure cannot take the form of a community structure that contains cliques. To consider these constraints and to exclude domain–structure combinations that are rarely observed in real-world, we generated problems with specific combinations. The combinations employed in \ours\ can be found in Figure~\ref{fig:appn1}.

\begin{figure}[!t]
\centering
\begin{subfigure}[t]{0.48\columnwidth}
    \centering
    \includegraphics[width=\linewidth]{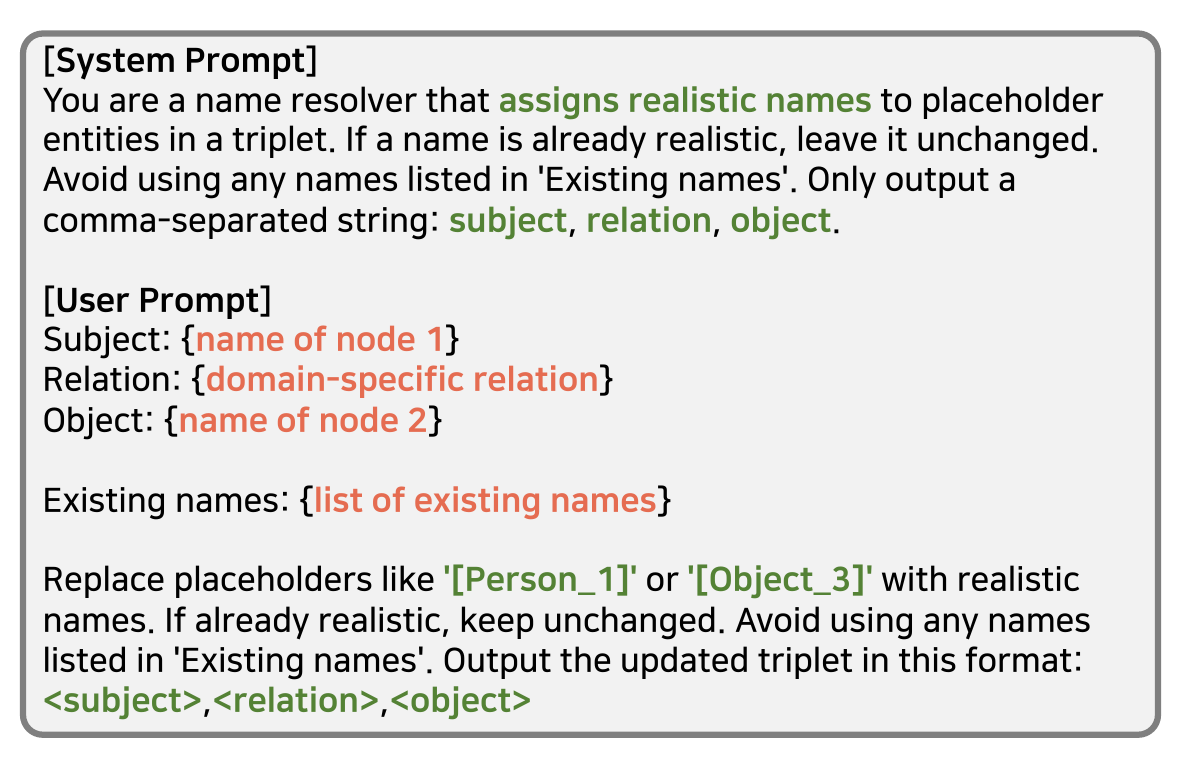}
    \caption{Node Name Assignment Prompts}
    \label{fig:appn2}
\end{subfigure}
\hfill
\begin{subfigure}[t]{0.48\columnwidth}
    \centering
    \includegraphics[width=\linewidth]{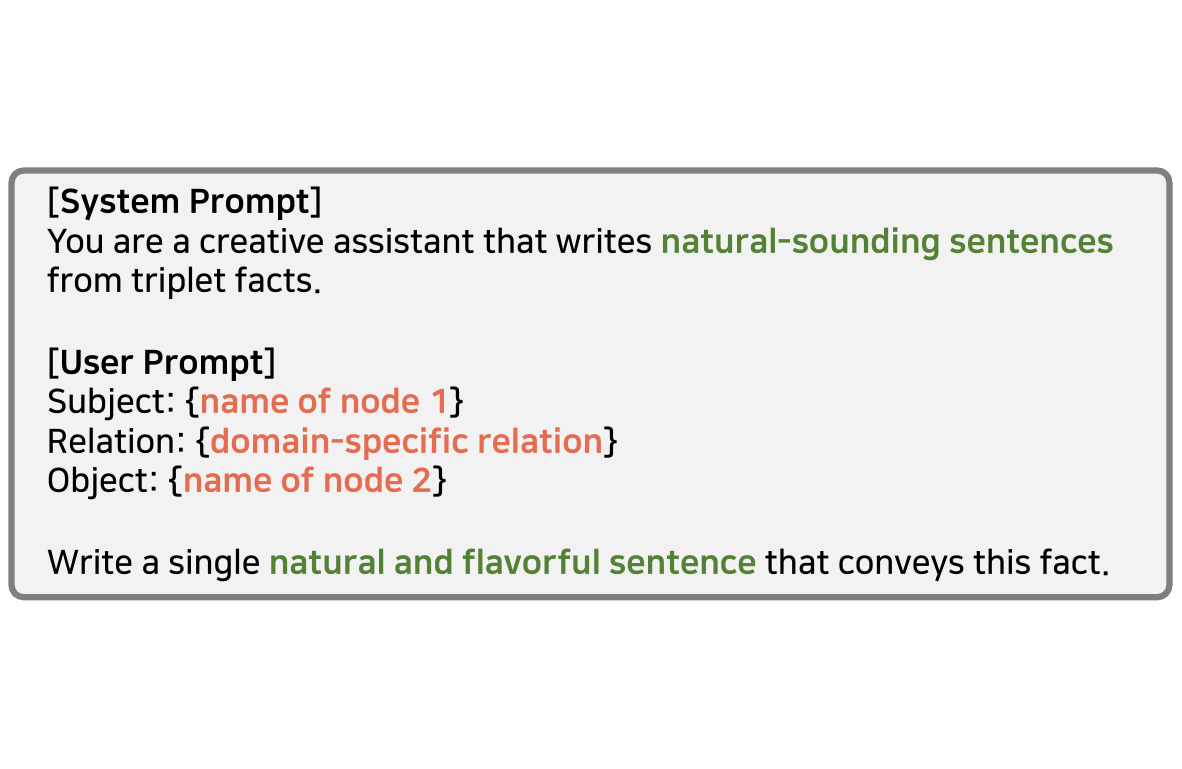}
    \caption{Cognitive Scenario Generation Prompts}
    \label{fig:appn3}
\end{subfigure}
\caption{User and system prompts used for generating cognitive scenarios.}
\end{figure}

The abstract structures are contextualized into cognitive scenarios by traversing each edge and generating natural-language sentences with GPT-4.1. For each edge, if one or more of its nodes have a placeholder name, \ours\ assigns names to those nodes. Figure~\ref{fig:appn2} shows the prompt used in this process. To provide domain information for naming, the prompt also includes the relation represented in the current edge. The generation is performed with a temperature of 1.0, and the output token length is limited to 10 tokens. To prevent duplicate names, the prompt contains a list of already assigned names, and the model’s output is validated up to three times to ensure that no duplicate names are introduced.

\setlength{\floatsep}{4pt}       
\setlength{\textfloatsep}{6pt}  
\setlength{\abovecaptionskip}{2pt}
\setlength{\belowcaptionskip}{0pt}


\begin{figure}[!t]
\centering
\begin{subfigure}[t]{0.48\columnwidth}
    \centering
    \includegraphics[width=\linewidth]{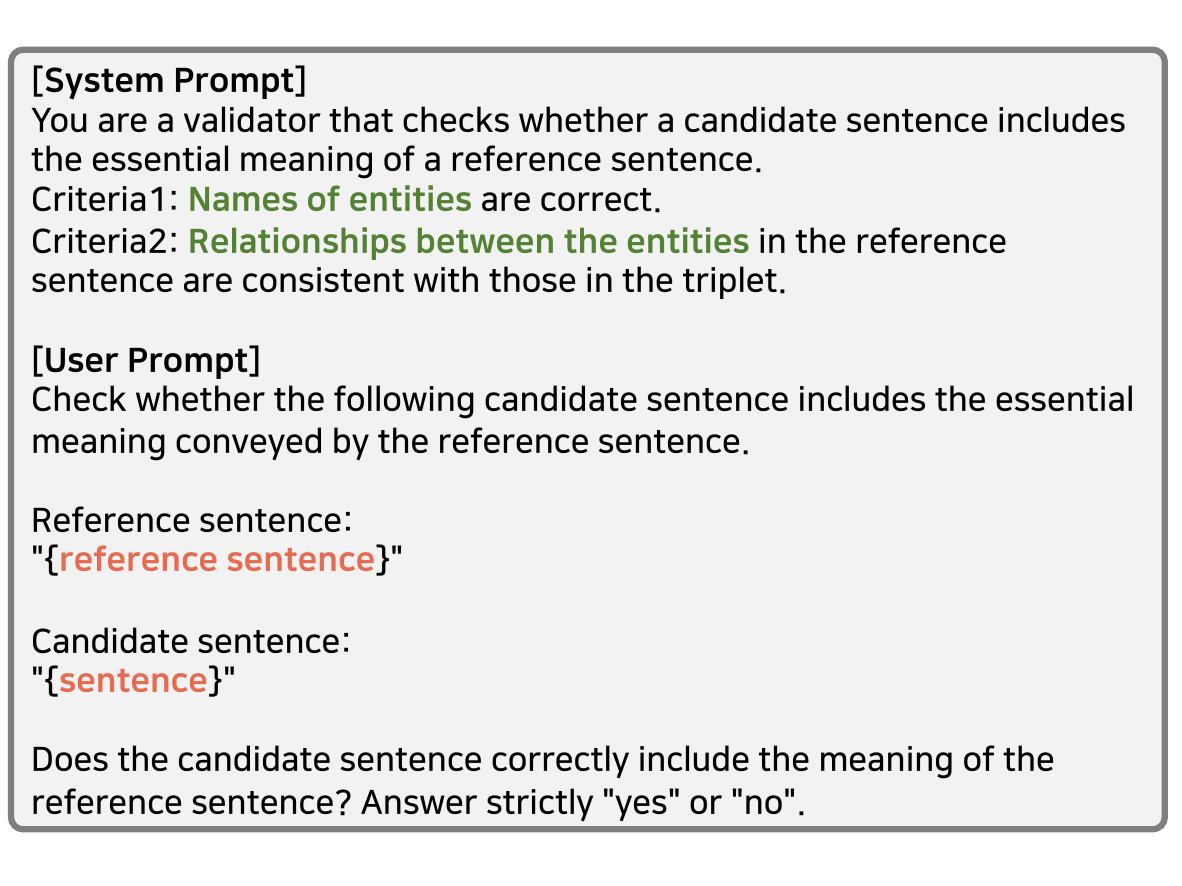}
    \caption{Sentence Validation Prompts}
    \label{fig:appn4}
\end{subfigure}
\hfill
\begin{subfigure}[t]{0.48\columnwidth}
    \centering
    \includegraphics[width=\linewidth]{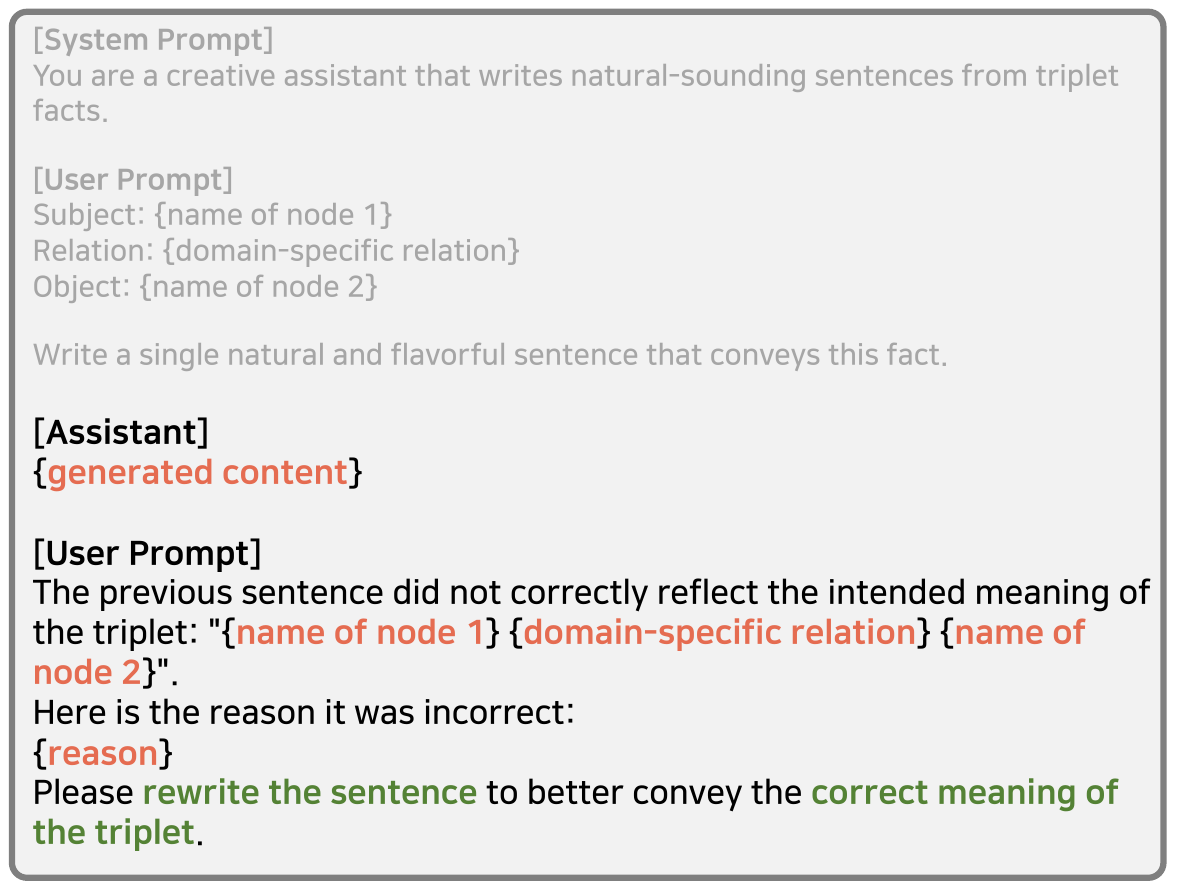}
    \caption{Cognitive Scenario Re-generation Prompts}
    \label{fig:appn5}
\end{subfigure}

\caption{Prompts used for validating generated sentences and re-generating cognitive scenarios.}
\label{fig:appn_validation}
\end{figure}



\begin{figure*}[!t]
\centering
\includegraphics[width=\columnwidth]{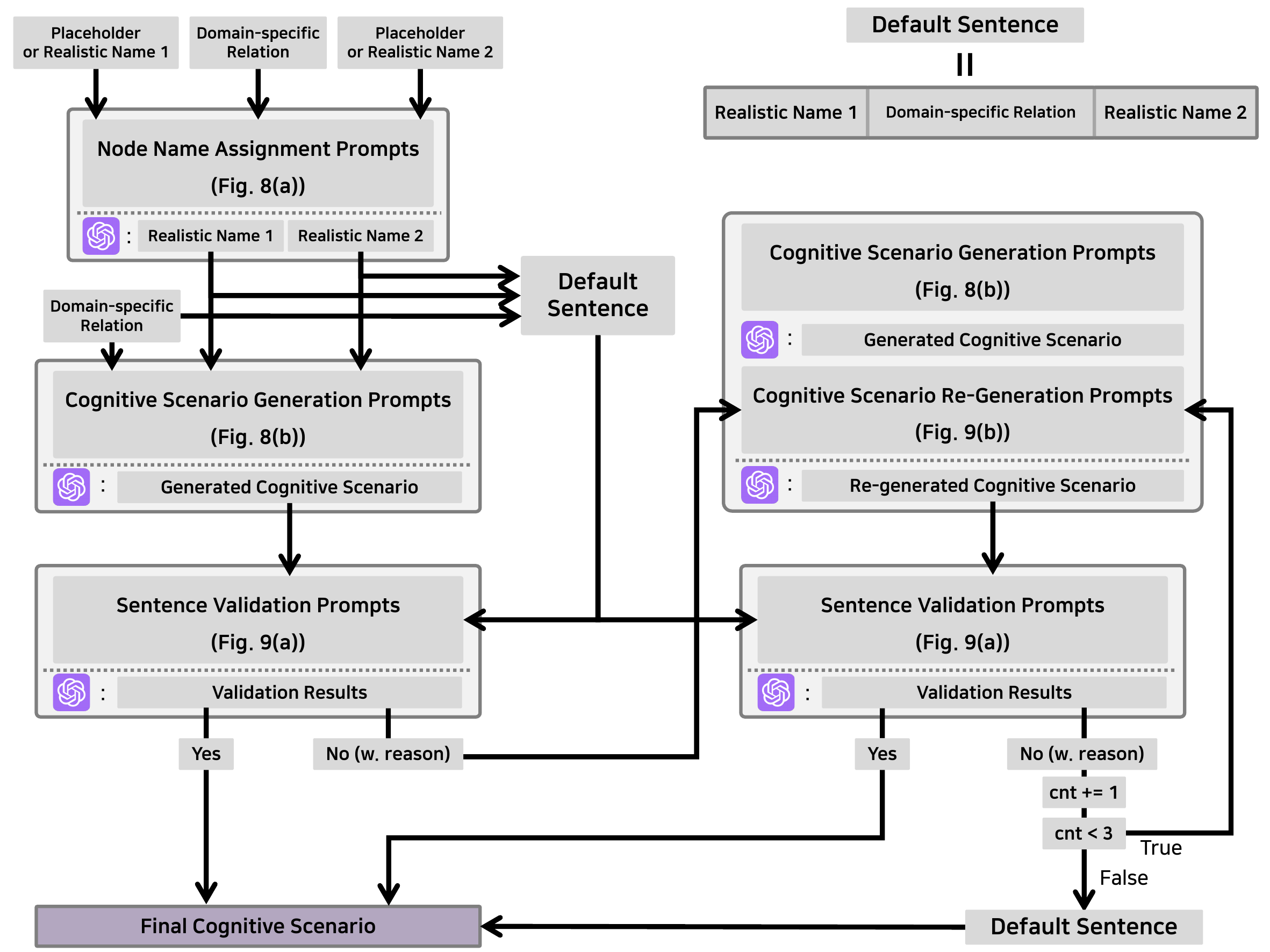}
\caption{Full process for contextualization of an edge.}
\label{fig:appn8}
\end{figure*}

\begin{figure*}[!h]
\centering
\includegraphics[width=\columnwidth]{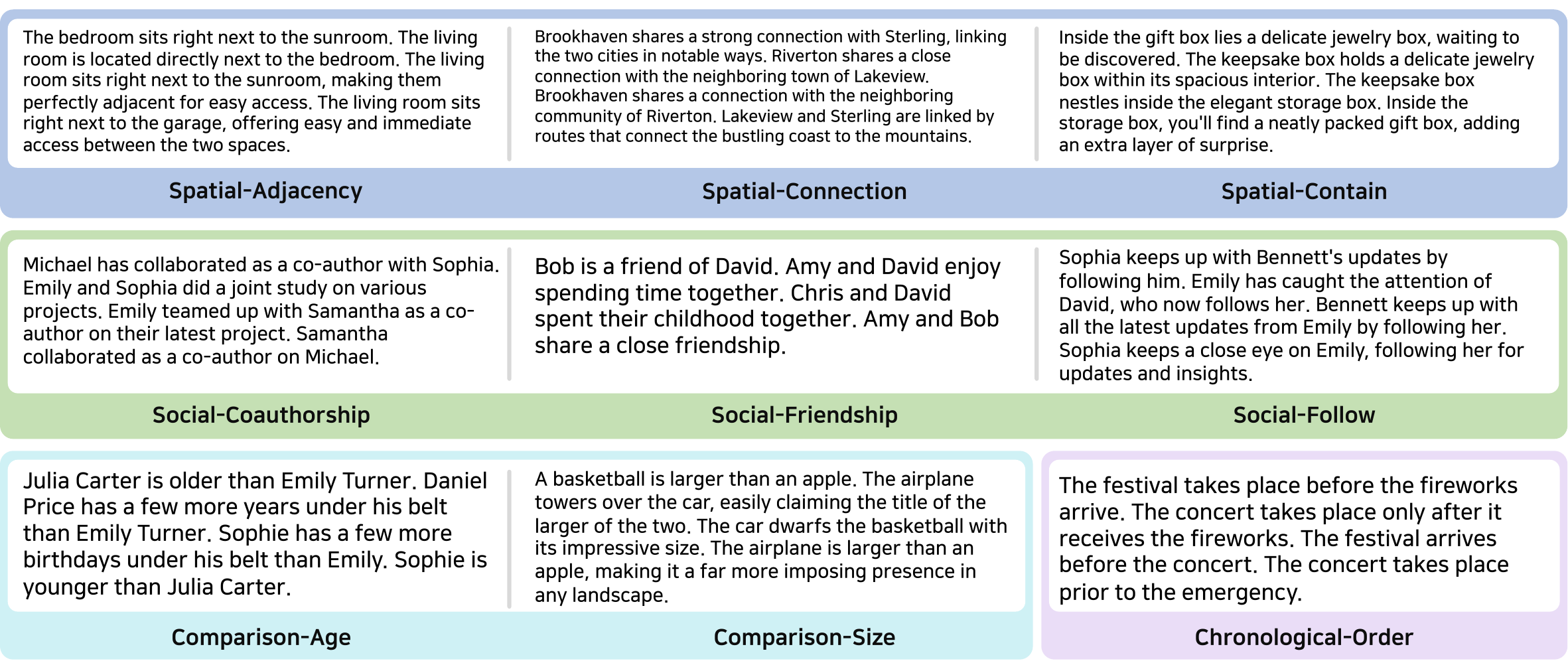}
\caption{Example contexts generated for each domain.}
\label{fig:appn_add}
\end{figure*}

After the names of both nodes are assigned, GPT-4.1 generates a natural-language sentence using the node names together with the relation associated with the selected domain. Figure~\ref{fig:appn3} shows the prompt used for generating such sentences. Since the generated sentence may fail to accurately reflect the given node names or relation, it undergoes up to three rounds of validation. Figure~\ref{fig:appn4} presents the prompt used for validation.  At each validation step, GPT-4.1 evaluates whether the generated sentence is semantically consistent with the default sentence composed of node names and domain-specific relations, based on two criteria. The first criterion assesses whether the names of the entities appearing in the generated sentence match those in the default sentence. The second criterion evaluates whether the relationships between the entities accurately reflect the relations specified in the default sentence. If the validation result is “no,” the model subsequently makes an explanation for the failure. The explanation is then provided back to the model, as shown in Figure~\ref{fig:appn5}, to guide the regeneration of the sentence. If all three validation attempts fail, the final sentence is constructed directly using the node names and the relation without further modification. Figure~\ref{fig:appn8} visualizes the full process of generating a cognitive scenario for a single edge during contextualization. Figure~\ref{fig:appn_add} illustrates example contexts generated for each domain.

\subsection{Examples of Generated Problems}\label{sec:app_example}
\begin{figure}[!t]
\centering
\begin{subfigure}[t]{0.48\columnwidth}
    \centering
    \includegraphics[width=\linewidth]{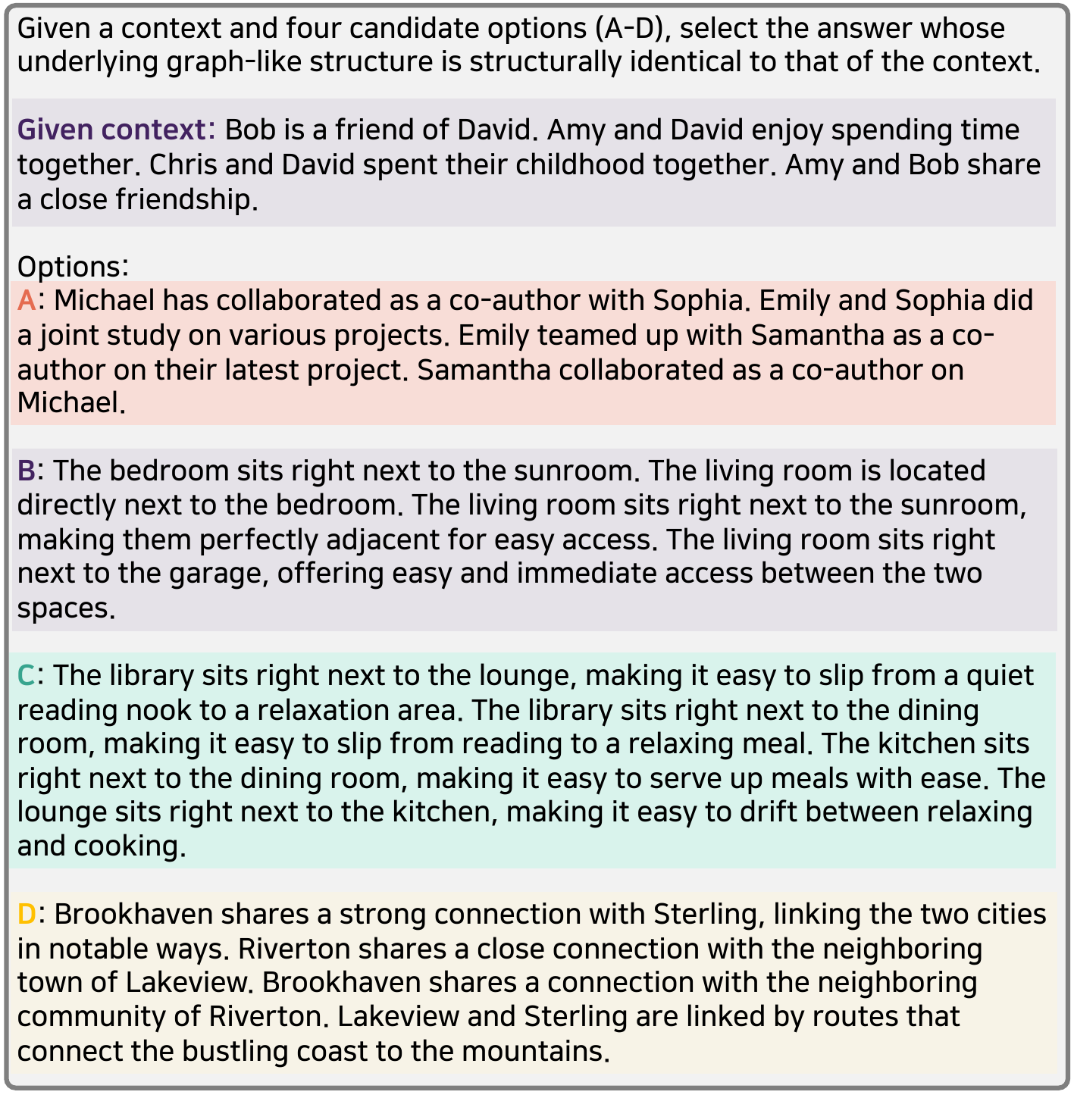}
    \caption{An example problem with undirected relations. Each context is instantiated from a different domain: the reference context corresponds to \textit{Social-Friendship}, while Context A is drawn from \textit{Social-Coauthorship}, Contexts B and C from \textit{Spatial-Adjacency}, and Context D from \textit{Spatial-Connection}.}
    \label{fig:appn7}
\end{subfigure}
\hfill
\begin{subfigure}[t]{0.48\columnwidth}
    \centering
    \includegraphics[width=\linewidth]{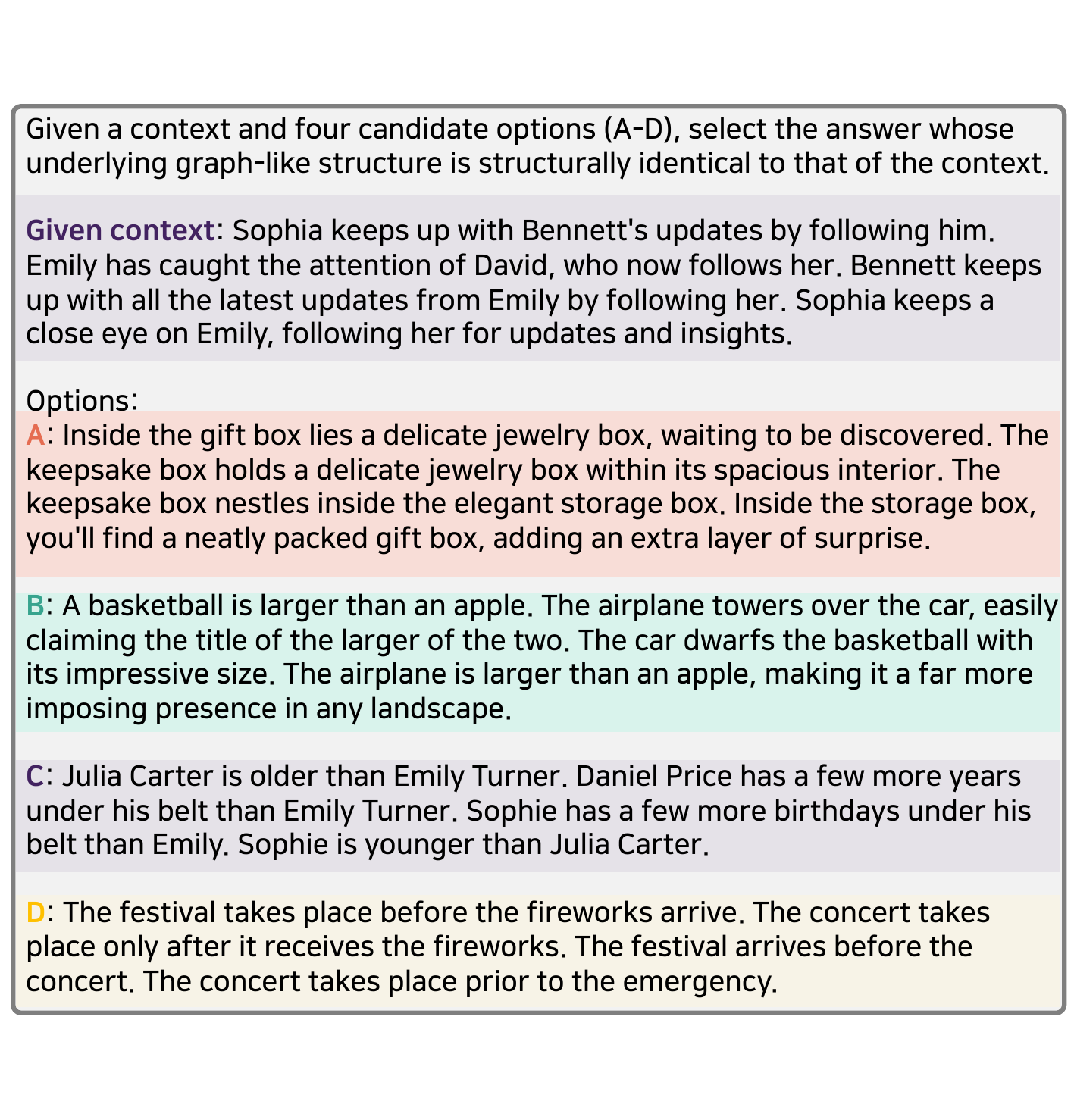}
    \caption{An example problem with directed relations. Each context is instantiated from a different domain: the reference context corresponds to \textit{Social-Follow}, while Context A is drawn from \textit{Spatial-Contain}, Context B from \textit{Comparison-Size}, Context C from \textit{Comparison-Age}, and Context D from \textit{Chronological-Order}.}
    \label{fig:appn9}
\end{subfigure}

\caption{Example problems with undirected (left) and directed (right) relations across diverse domains.}
\label{fig:appn_examples}
\end{figure}

\begin{figure}[!t]
\centering
\begin{subfigure}[t]{0.48\columnwidth}
    \centering
    \includegraphics[width=\linewidth]{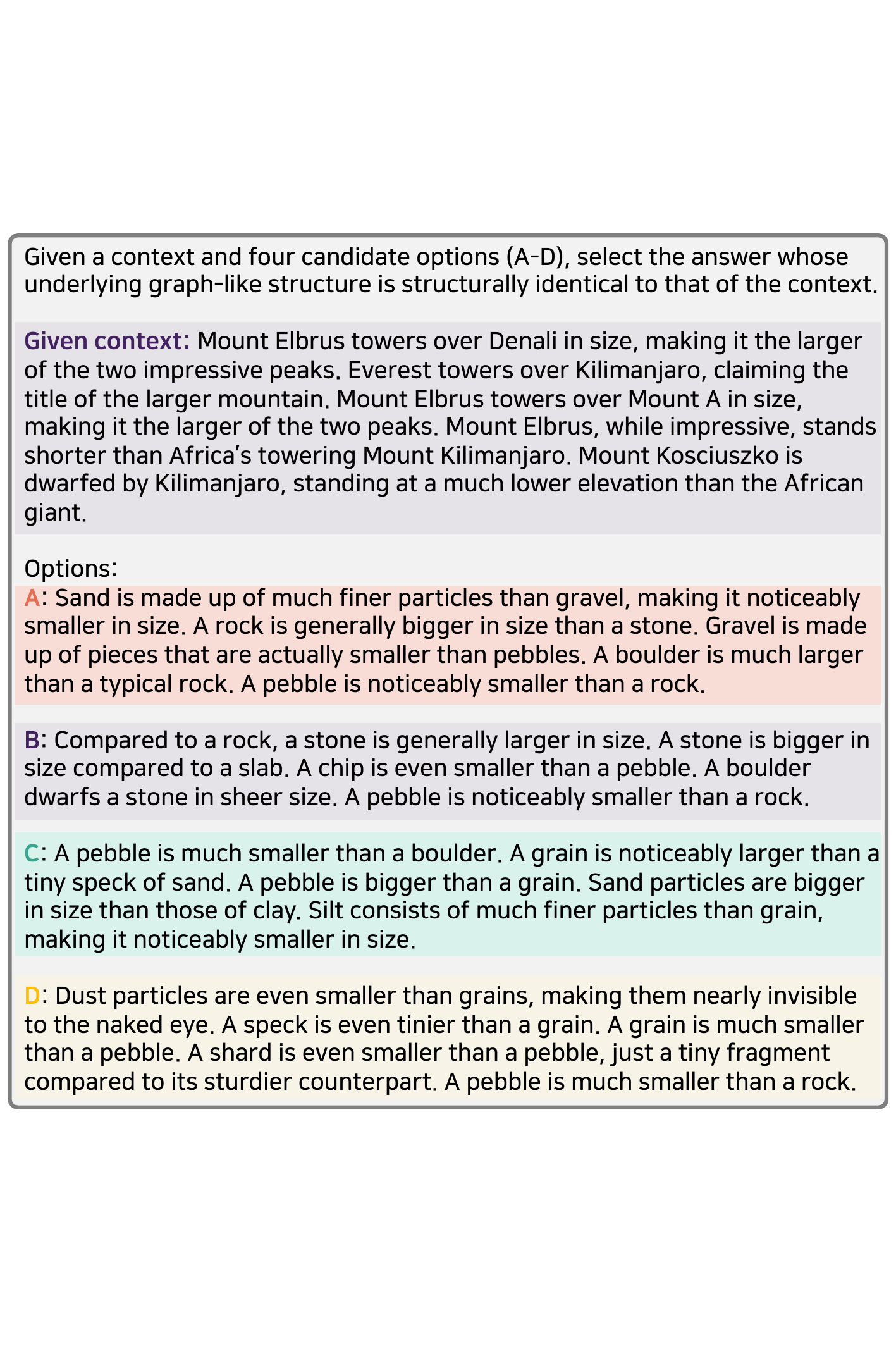}
    \caption{An example problem consisting of contexts whose underlying structure is a chain structure.}
    \label{fig:appn_chain}
\end{subfigure}
\hfill
\begin{subfigure}[t]{0.48\columnwidth}
    \centering
    \includegraphics[width=\linewidth]{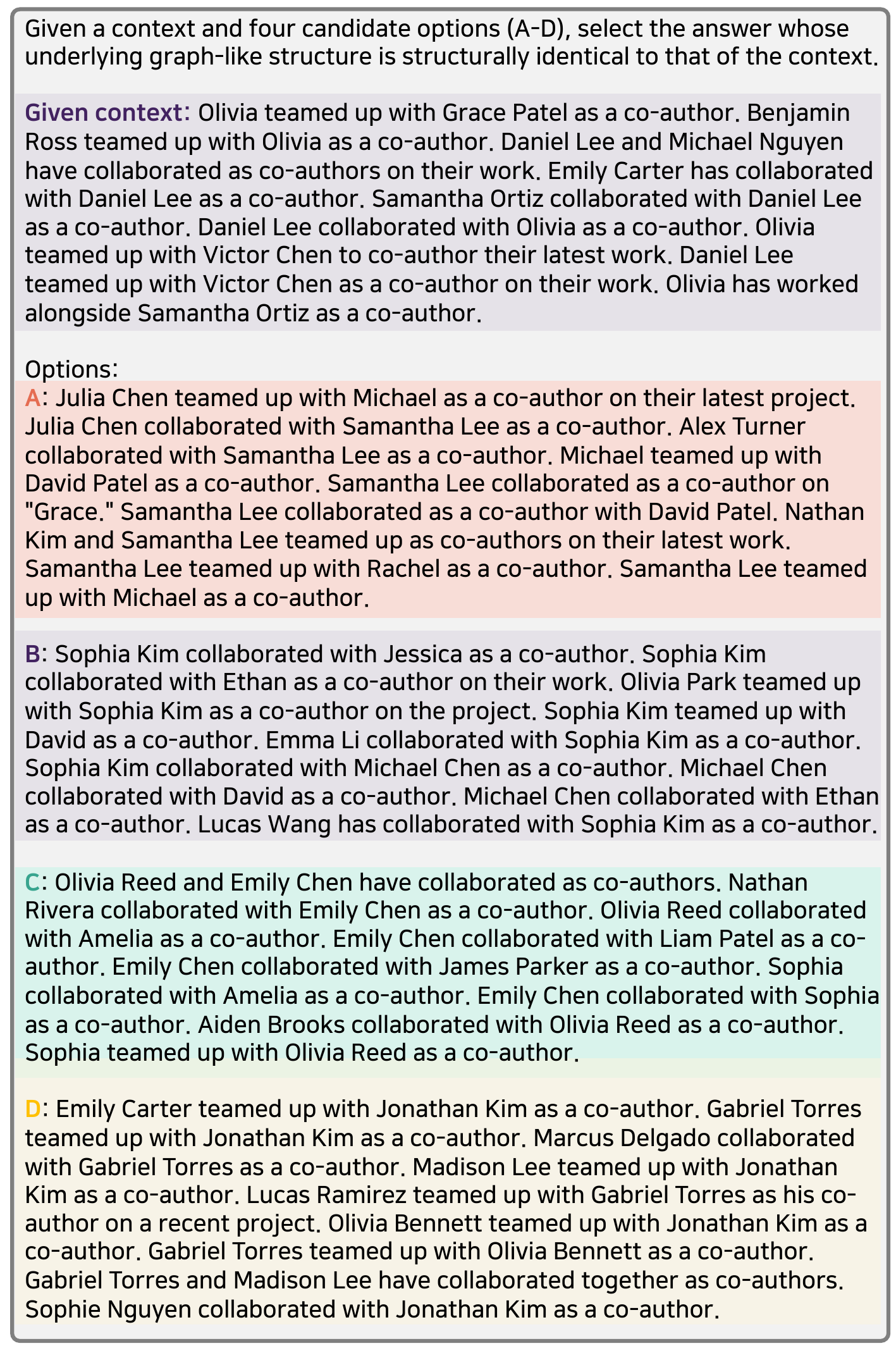}
    \caption{An example problem consisting of contexts whose underlying structure is a hub structure.}
    \label{fig:appn_hub}
\end{subfigure}

\caption{Example problems with different underlying structures: chain (left) and hub (right).}
\label{fig:appn_chain_hub}
\end{figure}

\begin{figure}[!t]
\centering
\begin{subfigure}[t]{0.48\columnwidth}
    \centering
    \includegraphics[width=\linewidth]{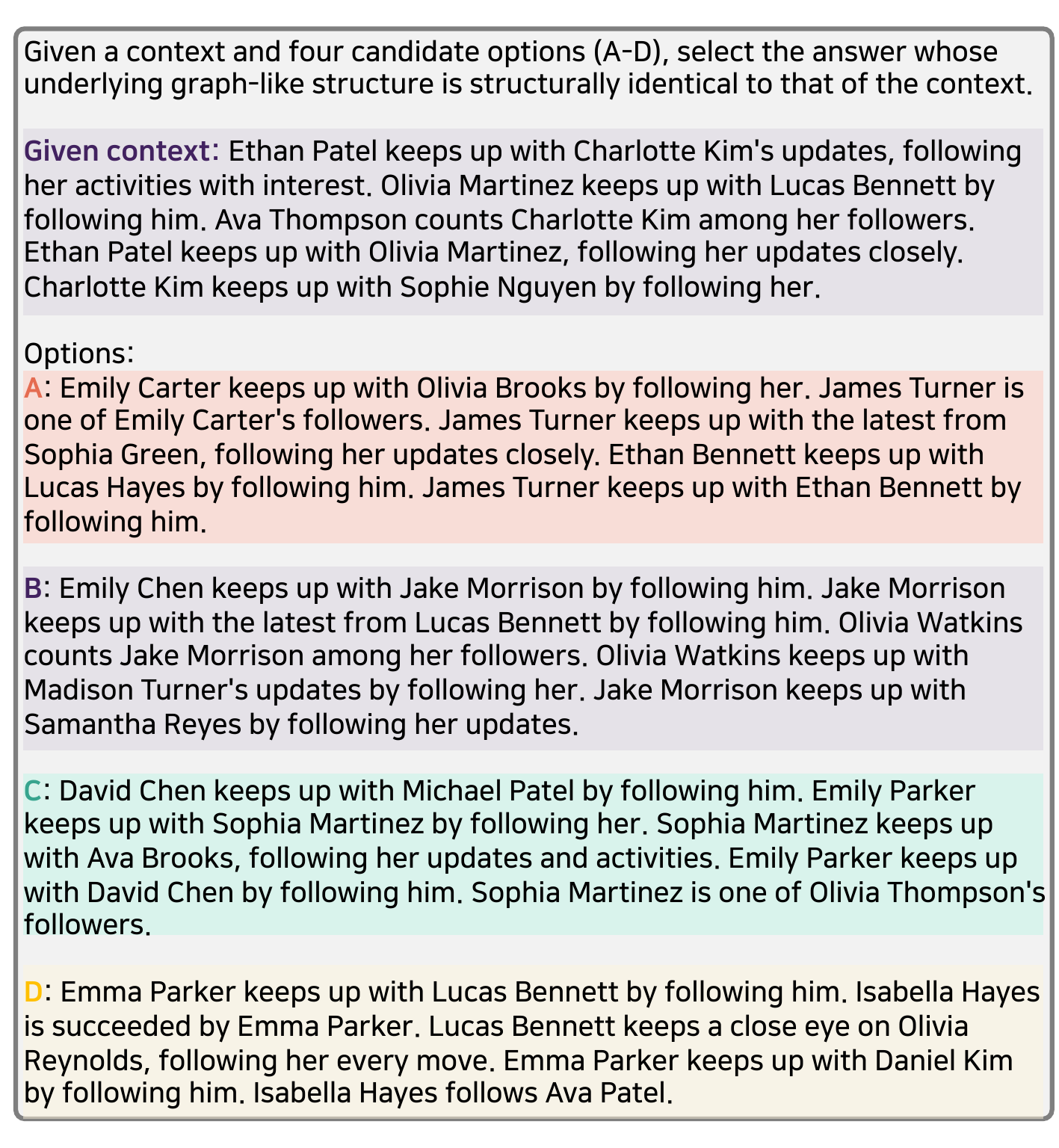}
    \caption{An example problem consisting of contexts whose underlying structure is a tree structure.}
    \label{fig:appn_tree}
\end{subfigure}
\hfill
\begin{subfigure}[t]{0.48\columnwidth}
    \centering
    \includegraphics[width=\linewidth]{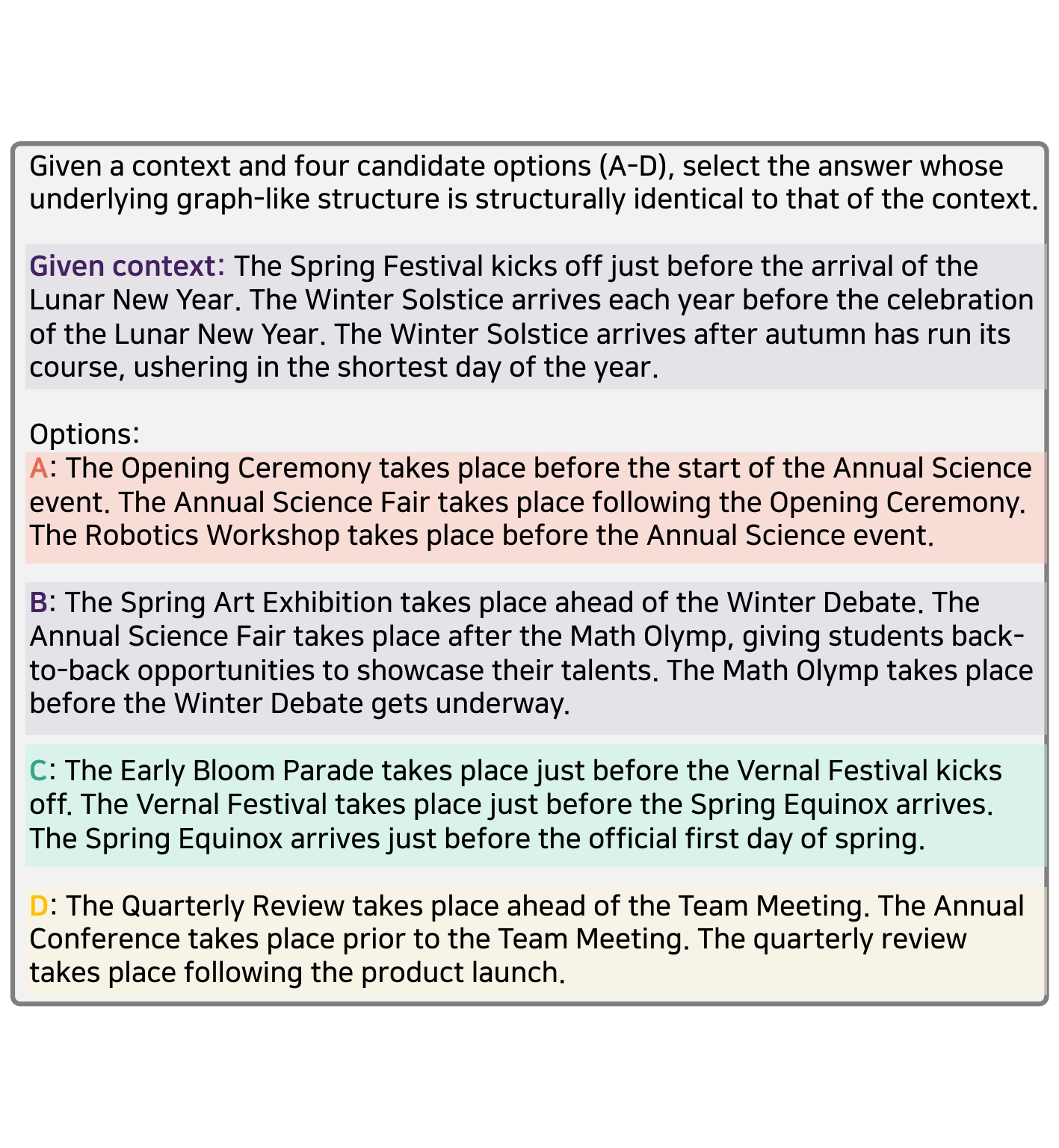}
    \caption{An example problem consisting of contexts whose underlying structure is a random graph.}
    \label{fig:appn_rand}
\end{subfigure}

\caption{Example problems with different underlying structures: tree (left) and random graph (right).}
\label{fig:appn_tree_rand}
\end{figure}

\begin{figure*}[!t]
\centering
\includegraphics[width=\columnwidth]{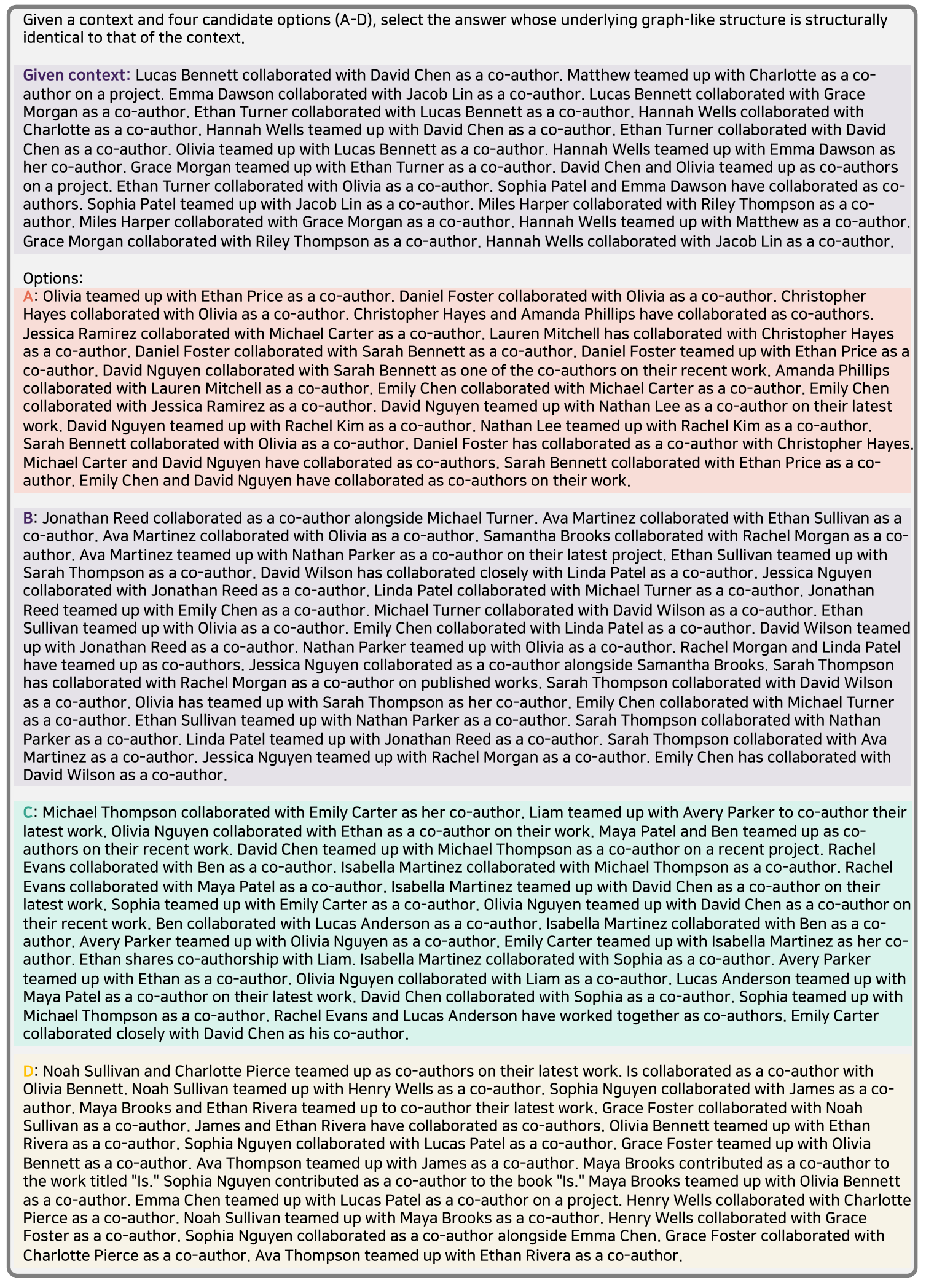}
\caption{An example problem consisting of contexts whose underlying structure is a community structure.}
\label{fig:appn_comm}
\end{figure*}

\ours\ generates problems that require identifying a candidate context whose underlying structure matches that of the reference context. 
Figures~\ref{fig:appn_chain}, \ref{fig:appn_hub}, \ref{fig:appn_tree}, \ref{fig:appn_comm}, and \ref{fig:appn_rand} present example problems, each consisting of contexts whose underlying structures correspond to chain, hub, tree, community, and random graph structures, respectively. Figure~\ref{fig:appn7} and~\ref{fig:appn9} show examples of the generated problems with domains sampled independently.


\section{Experimental Details}\label{sec:app_exp}
We generated 250 problems for each structure in the experiments in Section~\ref{sec:exp_structure} and Section~\ref{sec:exp_domain} and 1,000 problems for the random graph for scaling analysis in Section~\ref{sec:exp_scaling}. {The underlying graphs contain 3 to 18 nodes and 2 to 40 edges, with an average of 7.72 nodes and 10.13 edges per graph. On average, each context consists of 10.13 sentences, comprising 109.2 words, 688.3 characters, and 132.4 tokens. The average sentence length across all contexts is 10.87 words.} The temperature of LLMs was fixed at zero in all experiments. However, as LLM outputs may still vary slightly because of stochasticity and nondeterminism in the decoding process, we repeated each experiment three times to obtain more reliable results. The maximum token length was set to the default for closed-source models and to 4096 tokens for open-source models. For open-source LLMs, we use a batch size of 16. We report results using exact match, averaged across three runs. Since LLMs typically generate intermediate reasoning before presenting a final answer, we extract the prediction using predefined answer markers, such as “\textit{Answer}:” and “\textit{the answer is}.”. We then obtain the final prediction after removing any leading and trailing characters. Responses that could not be parsed were treated as incorrect as they failed to follow the instructions.


\section{Additional Experiments}

\subsection{Experimental Results of Heuristic Baselines}\label{sec:app_heuristic}
We evaluate three heuristic baselines to examine whether INSTILL can be solved using simple graph statistics or  semantic similarity. The \textit{simple count} selects a candidate whose number of nodes matches that of the reference context. When multiple candidates have the same node count as the reference, the baseline predicts uniformly at random among the candidates. The \textit{embedding similarity} encodes the reference and candidate contexts using BERT, computes their cosine similarities, and selects the candidate with the highest similarity. Since each task contains four candidates, uniformly random prediction yields an expected accuracy of $0.25$.


\subsubsection{Evaluation of Heuristic Baselines across Structural Families}\label{sec:heuristic_main}
Table~\ref{tab:heuristic_main} reports the results where the reference and candidate contexts are drawn from the same domain. The \textit{simple count} baseline performs near chance, reflecting our task construction, which controls for underlying structure by matching the number of entities across candidates whenever possible. The \textit{embedding similarity} baseline achieves only slightly higher accuracy than random prediction, indicating that semantic or lexical similarity provides little information for generalizing the abstract structure when domain information is shared across all contexts. These results suggest that the single-domain tasks cannot be reliably solved using simple shortcuts or semantic similarity.

\subsubsection{Evaluation of Heuristic Baselines under Domain Congruency}\label{sec:heuristic_cong}
Table~\ref{tab:heuristic_cong} presents the results under the congruent ($\equiv$) and incongruent ($\not\equiv$) settings. The \textit{simple count} baseline also remains close to random prediction in both settings. In contrast, the \textit{embedding similarity} baseline exhibits different behavior across the two settings. Its accuracy approaches $1.0$ in the congruent setting, but falls close to $0$ in the incongruent setting, where the correct candidate belongs to a different domain, showing how reliance on domain cues can widen the performance gap between the two experimental settings.


\begin{table*}[!t]
\caption{Performance of the node-count, edge-count, and embedding-similarity heuristic baselines, measured by accuracy. \textit{Rand.} and \textit{All} indicate random graphs and the average over structures.}
\small
\centering
\renewcommand{\arraystretch}{1}
\setlength{\tabcolsep}{0.4em}  
\begin{tabular}{l c c c c c c}
\toprule
 & \multicolumn{1}{c}{\textit{Chain}}
 & \multicolumn{1}{c}{\textit{Hub}}
 & \multicolumn{1}{c}{\textit{Tree}} 
 & \multicolumn{1}{c}{\textit{Community}}
 & \multicolumn{1}{c}{\textit{Rand.}}
 & \multicolumn{1}{c}{\textit{All}} \\
\addlinespace[1pt]
\hline
\addlinespace[1pt]
Simple count & 0.25 $\pm$ 0.00 & 0.25 $\pm$ 0.00 & 0.25 $\pm$ 0.00 & 0.25 $\pm$ 0.00 & 0.25 $\pm$ 0.00 & 0.25 $\pm$ 0.00  \\
Embedding similarity & 0.21 $\pm$ 0.00 & 0.32 $\pm$ 0.00 & 0.25 $\pm$ 0.00 & 0.38 $\pm$ 0.00 & 0.31 $\pm$ 0.00 & 0.30 $\pm$ 0.00  \\
\hline 
\end{tabular}
\label{tab:heuristic_main}
\end{table*}

\begin{table*}[!t]
\caption{Performance of the node-count, edge-count, and embedding-similarity heuristic baselines under congruent ($\equiv$) and incongruent ($\not\equiv$) settings. \textit{Rand.} and \textit{All} indicate random graphs and the average over structures.}
\small
\centering
\renewcommand{\arraystretch}{1} 
\setlength{\tabcolsep}{0.7em}  
\begin{tabular}{lc@{\hspace{0.2em}}c c@{\hspace{0.2em}}c c@{\hspace{0.2em}}c c@{\hspace{0.2em}}c c@{\hspace{0.2em}}c c@{\hspace{0.2em}}c}
\toprule
 & \multicolumn{2}{c}{\textit{Chain}}
 & \multicolumn{2}{c}{\textit{Hub}}
 & \multicolumn{2}{c}{\textit{Tree}} 
 & \multicolumn{2}{c}{\textit{Community}}
 & \multicolumn{2}{c}{\textit{Rand.}}
 & \multicolumn{2}{c}{\textit{All}} \\
 & $\equiv$ & $\not\equiv$ & $\equiv$ & $\not\equiv$ & $\equiv$ & $\not\equiv$ & $\equiv$ & $\not\equiv$ & $\equiv$ & $\not\equiv$ & $\equiv$ & $\not\equiv$ \\
\addlinespace[1pt]
\hline
\addlinespace[1pt]
Simple count   & 0.25 / & 0.25 & 0.25 / & 0.25 & 0.25 / & 0.25 & 0.25 / & 0.25 & 0.25 / & 0.25 & 0.25 / & 0.25 \\
Embedding similarity    & 1.00 / & 0.00 &  1.00 / & 0.00 &  1.00 / & 0.00 &  1.00 / & 0.00 &  1.00 / & 0.01 &  1.00 / & 0.00 \\
\addlinespace[-2pt]
\bottomrule
\end{tabular}
\label{tab:heuristic_cong}
\end{table*}

Taken together, these findings show that simple counting does not introduce a predictive bias in either evaluation setting, while embedding similarity captures the intended semantic alignment of the congruent setting without solving the underlying structural-matching problem. Although these baselines do not rule out every possible shortcut, they provide evidence that INSTILL cannot be reliably solved through simple graph-size heuristics or surface-level embedding similarity alone.

\begin{table*}[!h]
\caption{Average number of reasoning tokens across structure families.}
\small
\centering
\renewcommand{\arraystretch}{1} 
\setlength{\tabcolsep}{1em}  
\begin{tabular}{l c c c c c c}
\toprule
 & \multicolumn{1}{c}{\textit{Chain}}
 & \multicolumn{1}{c}{\textit{Hub}}
 & \multicolumn{1}{c}{\textit{Tree}} 
 & \multicolumn{1}{c}{\textit{Community}}
 & \multicolumn{1}{c}{\textit{Rand.}}
 & \multicolumn{1}{c}{\textit{All}} \\
\addlinespace[1pt]
\hline
\addlinespace[1pt]
Gemini-2.5-Flash & 1849 & 2021 & 1781 & 1985 & 1714 & 1821 \\
Gemini-2.5-Flash-lite & 4816 & 4921 & 5197 & 8930 & 3122 & 4424 \\
GPT-4.1 & 1377 & 1467 & 1276 & 1522 & 1296 & 1339 \\
GPT-4.1-mini & 1338 & 1242 & 1167 & 1172 & 1351 & 1292 \\
GPT-4.1-nano & 693 & 634 & 728 & 570 & 750 & 704 \\
\hline 
\end{tabular}
\label{tab:reasoning}
\end{table*}

\subsection{Additional Analysis of Reasoning Effort}
\label{sec:reasoning}
We further examine whether differences in structural inference performance can be explained by the amount of inference-time reasoning used by each model. Table~\ref{tab:reasoning} reports the average number of reasoning tokens generated during inference. We observe no consistent monotonic relationship between reasoning length and accuracy. In particular, Gemini-2.5-Flash-Lite generates substantially more reasoning tokens than Gemini-2.5-Flash across all structure families, while exhibiting considerably lower accuracy. Within the GPT-4.1 family, GPT-4.1 and GPT-4.1-mini use comparable numbers of reasoning tokens despite a substantial difference in performance. These results suggest that the weaker structural inference of smaller models cannot be attributed solely to shorter reasoning traces. However, this analysis is not intended to establish a causal relationship between reasoning length and performance, as reasoning and tokenization strategies differ across model families.



\begin{table*}[!t]
\caption{Performance of structural inference under the original (\textit{org.}) and memory clearance setting (\textit{mem.}). \textit{Rand.} and \textit{All} indicate random graphs and the average over structures.}
\small
\centering
\renewcommand{\arraystretch}{1} 
\begin{tabular}{lc@{\hspace{0.4em}}c c@{\hspace{0.4em}}c c@{\hspace{0.4em}}c c@{\hspace{0.4em}}c c@{\hspace{0.4em}}c c@{\hspace{0.4em}}c}
\toprule
 & \multicolumn{2}{c}{\textit{Chain}}
 & \multicolumn{2}{c}{\textit{Hub}}
 & \multicolumn{2}{c}{\textit{Tree}} 
 & \multicolumn{2}{c}{\textit{Community}}
 & \multicolumn{2}{c}{\textit{Rand.}}
 & \multicolumn{2}{c}{\textit{All}} \\
 & \textit{org.} & \textit{mem.} & \textit{org.} & \textit{mem.} & \textit{org.} & \textit{mem.} & \textit{org.} & \textit{mem.} & \textit{org.} & \textit{mem.} & \textit{org.} & \textit{mem.} \\
 \hline
\addlinespace[1pt]
GPT-5.4 & 0.99 & 0.99 & 1.00 & 1.00 & 0.97 & 0.98 & 0.99 & 0.99 & 0.99 & 0.99 & 0.99 & 0.99 \\
GPT-5.4-nano & 0.92 & 0.88 & 1.00 & 0.98 & 0.93 & 0.93 & 0.99 & 0.99 & 0.95 & 0.95 & 0.96 & 0.94 \\
\addlinespace[1pt]
\hline
\addlinespace[1pt]
Grok-4 & 0.98 & 0.99 & 1.00 & 1.00 & 0.98 & 0.98 & 0.99 & 0.97 & 0.98 & 0.97 & 0.98 & 0.98 \\
Grok-3-mini & 0.58 & 0.41 & 0.82 & 0.57 & 0.55 & 0.41 & 0.35 & 0.38 & 0.78 & 0.66 & 0.62 & 0.55 \\
\bottomrule
\end{tabular}
\label{tab:memory_recall}
\end{table*}

\begin{figure}[!t]
\centering
\begin{subfigure}[t]{0.48\columnwidth}
    \centering
    \includegraphics[width=\linewidth]{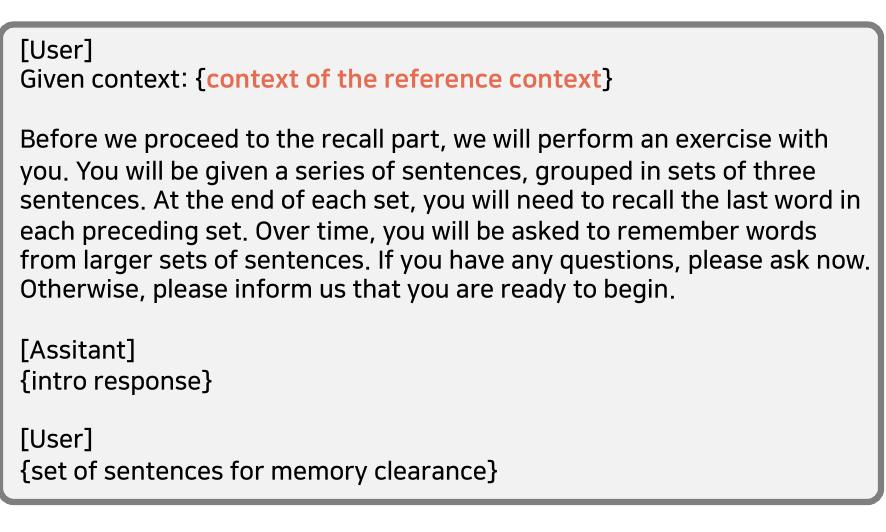}
    \caption{Templates for memory clearance experiments.}
    \label{fig:memory_clearance_prompt}
\end{subfigure}
\hfill
\begin{subfigure}[t]{0.48\columnwidth}
    \centering
    \includegraphics[width=\linewidth]{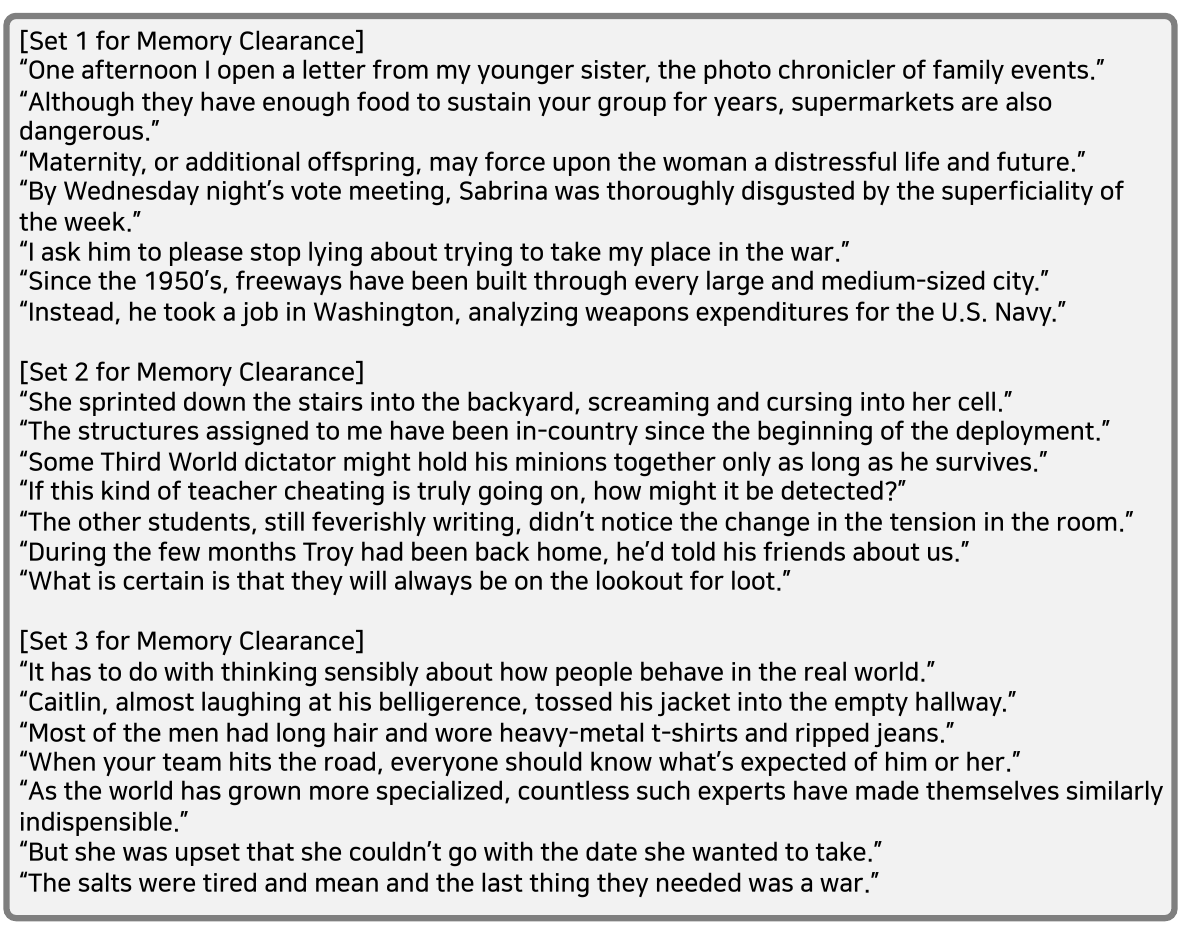}
    \caption{Sets of sentences for memory clearance experiments.}
    \label{fig:mem_sentences}
\end{subfigure}

\caption{Templates and sentences for memory clearance experiments.}
\label{fig:mem_clear}
\end{figure}



\subsection{Evaluation under Recalling Contexts} \label{sec:exp_recall}
We evaluate structural inference in a more challenging setting that requires models to transfer an abstract structure under an intervening memory load between exposure to the reference and candidate contexts. This setting allows us to examine whether models can preserve an abstracted structure under an additional memory load and subsequently transfer it across candidate contexts. For each task, with all contexts drawn from the same domain, we first present the reference context and insert a memory clearance stage before providing the candidates. 

Following~\citep{llm_recall}, we apply a word span test commonly used to measure human working memory capacity. In each round of the word span test, the model is presented with seven sentences and instructed to return the final word of each sentence in the original order. The test is repeated until the model produces an incorrect response, for a maximum of three rounds. After the word span test terminates, the candidate contexts are presented and the model performs the structural matching task using the previously observed reference context. The template prompt and sets of sentences for memory clearance experiments are provided in Figure~\ref{fig:memory_clearance_prompt} and Figure~\ref{fig:mem_sentences}.

As LLMs do not maintain an independent memory store and the reference context remains available within the input, this stage does not literally clear or erase the model's memory. Nevertheless, we refer to this intervention as \textit{memory clearance} to maintain consistency with the terminology used in related literature and to characterize the intervening task as shifting attention away from the reference before the model uses it to evaluate the candidate contexts. As shown in Table~\ref{tab:memory_recall}, we conduct the experiments on models that demonstrated competitive performance in the main evaluation, along with their smaller variants. Flagship models exhibit only marginal performance degradation after the intervention, indicating that they can reliably recall the reference context and preserve its abstract structure. In contrast, models that perform less reliably in the original setting, such as Grok-3-mini, suffer substantially larger declines, indicating that their structural inference is more vulnerable to interference from the intervening task.


\subsection{Additional Experimental Results on Open-source LLMs}\label{sec:app_open}
We conduct additional experiments on OpenAI’s open-source LLMs: GPT-OSS-20B and GPT-OSS-120B~\citep{oss}. We follow the same task construction and evaluation protocols as in the main experiments: Table~\ref{tab:open_main} corresponds to the single-domain setting in Section~\ref{sec:exp_structure}, while Table~\ref{tab:open_domain} evaluates the same congruent and incongruent conditions introduced in Section~\ref{sec:exp_domain}. All experiments on the open-source models are conducted using an NVIDIA RTX A6000. As shown in Tables~\ref{tab:open_main} and~\ref{tab:open_domain}, GPT-OSS-20B achieves lower overall performance than GPT-OSS-120B and exhibits a substantially larger accuracy drop from the congruent to the incongruent setting. This pattern is broadly similar to that observed in the closed-source models, with relatively strong performance on hub and random structures and weaker performance on chains and trees. Both GPT-OSS models perform particularly poorly on community structures, in line with the pronounced degradation observed for smaller models in the main experiments, such as Grok-3-mini relative to Grok-4. This may reflect the greater difficulty of recovering community structure from distributed relations. Both models also exhibit lower accuracy in the incongruent setting, indicating that structural transfer becomes more difficult when domain similarity no longer aligns with the correct candidate. The open-source models show patterns similar to those observed in the main experiments, including differences across model scales, structural families, and sensitivity to domains.

\begin{table*}[!t]
\caption{Performance of structural inference across families of abstract structures, measured by accuracy. \textit{Rand.} and \textit{All} indicate random graphs and the average over structures.}
\small
\centering
\renewcommand{\arraystretch}{1}
\setlength{\tabcolsep}{0.4em} 
\begin{tabular}{l c c c c c c}
\toprule
 & \multicolumn{1}{c}{\textit{Chain}}
 & \multicolumn{1}{c}{\textit{Hub}}
 & \multicolumn{1}{c}{\textit{Tree}} 
 & \multicolumn{1}{c}{\textit{Community}}
 & \multicolumn{1}{c}{\textit{Rand.}}
 & \multicolumn{1}{c}{\textit{All}} \\
\addlinespace[1pt]
\hline
\addlinespace[1pt]
GPT-OSS-120b & 0.65 $\pm$ 0.01 & 0.78 $\pm$ 0.03 & 0.55 $\pm$ 0.02 & 0.09 $\pm$ 0.00 & 0.81 $\pm$ 0.02 & 0.57 $\pm$ 0.00  \\
GPT-OSS-20b & 0.38 $\pm$ 0.01 & 0.36 $\pm$ 0.05 & 0.36 $\pm$ 0.04 & 0.00 $\pm$ 0.00 & 0.56 $\pm$ 0.00 & 0.33 $\pm$ 0.02  \\
\hline 
\end{tabular}
\label{tab:open_main}
\end{table*}

\begin{table*}[!t]
\caption{Performance of structural inference across families of abstract structures under congruent ($\equiv$) and incongruent ($\not\equiv$) settings. \textit{Rand.} and \textit{All} indicate random graphs and the average over structures.}
\small
\centering
\renewcommand{\arraystretch}{1} 
\setlength{\tabcolsep}{0.7em} 
\begin{tabular}{lc@{\hspace{0.2em}}c c@{\hspace{0.2em}}c c@{\hspace{0.2em}}c c@{\hspace{0.2em}}c c@{\hspace{0.2em}}c c@{\hspace{0.2em}}c}
\toprule
 & \multicolumn{2}{c}{\textit{Chain}}
 & \multicolumn{2}{c}{\textit{Hub}}
 & \multicolumn{2}{c}{\textit{Tree}} 
 & \multicolumn{2}{c}{\textit{Community}}
 & \multicolumn{2}{c}{\textit{Rand.}}
 & \multicolumn{2}{c}{\textit{All}} \\
 & $\equiv$ & $\not\equiv$ & $\equiv$ & $\not\equiv$ & $\equiv$ & $\not\equiv$ & $\equiv$ & $\not\equiv$ & $\equiv$ & $\not\equiv$ & $\equiv$ & $\not\equiv$ \\
\addlinespace[1pt]
\hline
\addlinespace[1pt]
GPT-OSS-120b   & 0.85 / & 0.53 & 0.90 / & 0.84 & 0.83 / & 0.43 & 0.23 / & 0.08 & 0.89 / & 0.61 & 0.74 / & 0.50 \\
GPT-OSS-20b    & 0.62 / & 0.30 & 0.46 / & 0.43 & 0.74 / & 0.25 & 0.04 / & 0.00 & 0.65 / & 0.42 & 0.50 / & 0.28 \\
\addlinespace[-2pt]
\bottomrule
\end{tabular}
\label{tab:open_domain}
\end{table*}

\begin{table}[t]
    \centering
    \caption{{Sensitivity of structural inference performance to task instructions. Accuracy is reported as mean $\pm$ standard deviation, with $\Delta$ indicating the change in percentage points from the original instruction prompt to the revised instruction prompt.}}
    \label{tab:prompt-wording}
    \setlength{\tabcolsep}{10pt}
    {\begin{tabular}{lccc}
        \toprule
        Model & Original Instruction & Revised Instruction & $\Delta$ \\
        \midrule
        GPT-5.4      & $0.987 \pm 0.005$ & $0.973 \pm 0.005$ & $-1.4$ \\
        GPT-5.4-mini & $0.959 \pm 0.005$ & $0.907 \pm 0.015$ & $-5.2$ \\
        \midrule
        GPT-5        & $0.964 \pm 0.005$ & $0.890 \pm 0.009$ & $-7.4$ \\
        GPT-5-mini   & $0.960 \pm 0.007$ & $0.816 \pm 0.002$ & $-14.4$ \\
        \midrule
        GPT-4.1      & $0.681 \pm 0.009$ & $0.382 \pm 0.010$ & $-29.9$ \\
        GPT-4.1-mini & $0.543 \pm 0.021$ & $0.349 \pm 0.029$ & $-19.4$ \\
        \bottomrule
    \end{tabular}}
\end{table}

\subsection{{Sensitivity to Explicit Graph Terminology}}
\label{sec:prompt-wording}


{We further investigate whether structural inference depends on explicit references to graph structures in the task instruction. We compare the original instruction, “Select the option whose underlying graph-like structure is structurally identical,” with a revised instruction, “Which situation preserves the same relationships as the reference?”. The revised instruction removes explicit graph terminology while preserving the objective of identifying relational patterns. We conduct the experiments on random graphs using the same setting as in Section~\ref{sec:exp_structure} with the GPT series, where the reference and all candidates share the same domain to prevent domain similarity from serving as a shortcut.}

{As shown in Table~\ref{tab:prompt-wording}, overall performance decreases across the models under the revised instruction, although the magnitude of the decline varies considerably. This decrease may reflect differences in the clarity of the task instructions, as the original instruction explicitly directs models to infer graph-like structures, whereas the revised instruction describes the task in more general terminology. Notably, despite the overall decrease, the relative performance trends across models remain consistent with our main experimental findings. Models in the GPT-5 and GPT-5.4 families continue to outperform those in the GPT-4.1 family, and the relative ordering within each model family is preserved. However, the extent of the decline differs across models, suggesting varying sensitivity to less explicit task instructions. These findings indicate that while instruction formulation affects structural inference performance, the performance differences across model variants observed in \ours\ persist even without explicit references to graph structures.}

\subsection{{Evaluation under the Identical Degree Sequence}}\label{sec:degree-matching}


{We further investigate whether models rely on degree sequences as a shortcut for structural inference, complementing our analyses of domain similarity and heuristic cues in Appendix~\ref{sec:app_heuristic}. Since a node degree indicates the number of relations involving an entity, models may exploit patterns of entity mentions to identify the correct candidate. We construct 500 questions from the random graph family using graphs with 6 to 9 nodes. Following the setting in Section~\ref{sec:exp_structure}, the reference and all candidates share the same domain, number of nodes, and number of edges. We compare two conditions, each comprising 250 questions. In one condition, only the correct candidate shares the reference's degree sequence (Unmatched), whereas in the other, all candidates share the same degree sequence as the reference(Matched). In both conditions, the distractors are non-isomorphic to the reference.}

{As shown in Table~\ref{tab:degree-matching}, GPT-5.4 and GPT-5 maintain strong performance even when all candidates share the identical degree sequence of the reference context. Since degree sequences cannot distinguish the correct candidate from non-isomorphic distractors under this condition, their strong performance cannot be explained solely by degree-based heuristic cues. In contrast, their mini variants exhibit larger performance declines under this more challenging condition. This pattern is consistent with our main findings, as models that achieve higher performance on structural inference tasks tend to show smaller performance declines under more challenging conditions.}
\begin{table}[t]
    \centering
    \caption{{Performance of structural inference under different degree sequence conditions. Accuracy is reported as mean $\pm$ standard deviation, with $\Delta$ indicating the change in percentage points.}}
    \label{tab:degree-matching}
    \setlength{\tabcolsep}{10pt}
    {\begin{tabular}{lccc}
        \toprule
        Model & Unmatched & Matched & $\Delta$ \\
        \midrule
        GPT-5.4      & $0.996 \pm 0.000$ & $0.991 \pm 0.005$ & $-0.5$  \\
        GPT-5.4-mini & $0.981 \pm 0.005$ & $0.877 \pm 0.007$ & $-10.4$ \\
        \midrule
        GPT-5        & $0.975 \pm 0.006$ & $0.955 \pm 0.014$ & $-2.0$  \\
        GPT-5-mini   & $0.975 \pm 0.006$ & $0.927 \pm 0.008$ & $-4.8$  \\
        \bottomrule
    \end{tabular}}
\end{table}
\newpage

\clearpage
\newpage


\end{document}